\pdfoutput=1
\PassOptionsToPackage{table}{xcolor}
\documentclass[11pt]{article}

\usepackage[preprint]{acl}

\usepackage{times}
\usepackage[T1]{fontenc}
\usepackage[utf8]{inputenc}
\usepackage{microtype}
\usepackage{inconsolata}
\usepackage{graphicx}
\usepackage{amsmath}
\usepackage{amssymb}
\usepackage{enumitem}
\usepackage{booktabs}
\usepackage{xcolor}
\usepackage{tcolorbox}
\usepackage{hyperref}
\graphicspath{{img/}{./}}
\newcommand\refsbreak{}
\makeatletter
\def\FB@chk#1{\gdef\FB@any{1}\ifdim\wd#1<\textwidth\gdef\FB@one{1}\fi}
\newcommand\FloatBarrier{\par\gdef\FB@any{0}\gdef\FB@one{0}%
  \begingroup\let\@elt\FB@chk\@botlist\@deferlist\@dbldeferlist\endgroup
  \if1\FB@one\typeout{FBPENDING end of \thesection}\clearpage
  \else\if1\FB@any\typeout{FBWIDE end of \thesection}\if@firstcolumn\newpage\null\fi\newpage\fi\fi}
\makeatother

\definecolor{rowsup}{HTML}{B5C4D1}
\definecolor{rowweak}{HTML}{D1DAE2}
\definecolor{rowund}{HTML}{DDD8D0}
\definecolor{rowdmg}{HTML}{F3C9C4}

\newtcolorbox{genbox}[2]{colback=#1,colframe=#1!60!black,arc=3mm,
  boxrule=0.6pt,left=2mm,right=2mm,top=1mm,bottom=1mm,title={#2},
  fonttitle=\small\bfseries,coltitle=black}

\title{The Erasure Index:\\Your Model Still Remembers What It Unlearned}

\author{
  \textbf{Anna Borisiuk\textsuperscript{1}},
  \textbf{Andrey Savchenko\textsuperscript{2,4}},
  \textbf{Alexander Panchenko\textsuperscript{3,1}},
  \textbf{and Elena Tutubalina\textsuperscript{1}}\\
  \textsuperscript{1}AIRI,
  \textsuperscript{2}Sber AI Lab,
  \textsuperscript{3}Skoltech \\
    \textsuperscript{4}HSE University, Laboratory for Theoretical Foundations of AI Models \\
  \small{
    \textbf{Correspondence:} \href{mailto:a8or1suk@gmail.com}{a8or1suk@gmail.com}
  }
  }

\begin{document}
\maketitle

\begin{abstract}
Unlearning benchmarks check whether a model stops producing target facts, which cannot separate removed from hidden knowledge. We show that the cost of relearning can tell them apart. The Erasure Index (EI) divides the steps to relearn forgotten facts by the steps the model needed before unlearning to learn invented facts. We audit three model families (4B to 8B), six methods and three factual question-answering benchmarks at three seeds, after fine-tuning each model to answer the forget and retain facts. Where this can be settled, facts are hidden, not removed. On TOFU, checkpoints that forget cleanly relearn facts in 16--31\% of the steps a model trained without them needs. Training on half the forgotten facts restores some of the other half, and repeating the question lifts one checkpoint's forget recall from 0.08 to 0.78. Of the 24 configurations that forget cleanly at every seed, 15 relearn faster than a small invented set is learned, at all seeds. The others relearn more slowly at some or all seeds, but none shows removal: their cost comes with factors such as instability under data shuffling or a diverging optimizer. On RWKU, all four single-seed results that look like erasure come with broken generation, so high relearning cost alone does not show erasure.
\end{abstract}

\section{Introduction}
\label{sec:intro}

Machine unlearning promises to remove targeted knowledge, such as private facts, copyrighted text or hazardous capabilities, from a trained model~\cite{nguyen2025survey}. Benchmarks score a method by its outputs, that is, whether the model stops producing the targeted facts while still answering the facts it should keep (retention). This paper asks what that score leaves open. After a successful unlearning run, is the knowledge gone, or hidden?

The distinction matters, because hidden knowledge can resurface under an adversary's fine-tuning or under benign downstream training. Recent work shows that relearning often restores unlearned behavior \citep{xu2025unlearning, sondej2026repselect}, but reports the return as a final accuracy after a fixed retraining budget, under protocols that differ by method and model. Such a score says how much came back, not how cheaply. Cost needs a reference, since a step count is cheap for a fast learner and costly for a slow one; the model supplies it.

The Erasure Index (EI) divides the LoRA adapter steps needed to bring the forgotten facts back (\emph{revival}) by those the same model, before unlearning, needs to learn invented facts. Each model is first fine-tuned until it answers both the forget and retain facts, so revival only restores facts the model already held. If unlearning had removed the facts, bringing them back would cost about as much as learning them anew. On synthetic knowledge, a model trained without the facts, an \emph{oracle}, measures that cost directly. Real knowledge has no oracle, so we bracket erasure with two invented sets, learned faster (easy set) and more slowly (hard set) than erased facts would be relearned; oracles confirm in all but one case that erasure reads above 1 on the easy set and below 1 on the hard one (\S\ref{sec:ei}). The main text reports the easy set. A configuration that reads below 1 there at every seed is \emph{suppressed}: in our runs, each such configuration also reads below the lowest oracle reading on its model, so its facts come back faster than erased facts would.

\begin{figure*}[t]
\centering
\includegraphics[width=0.98\linewidth]{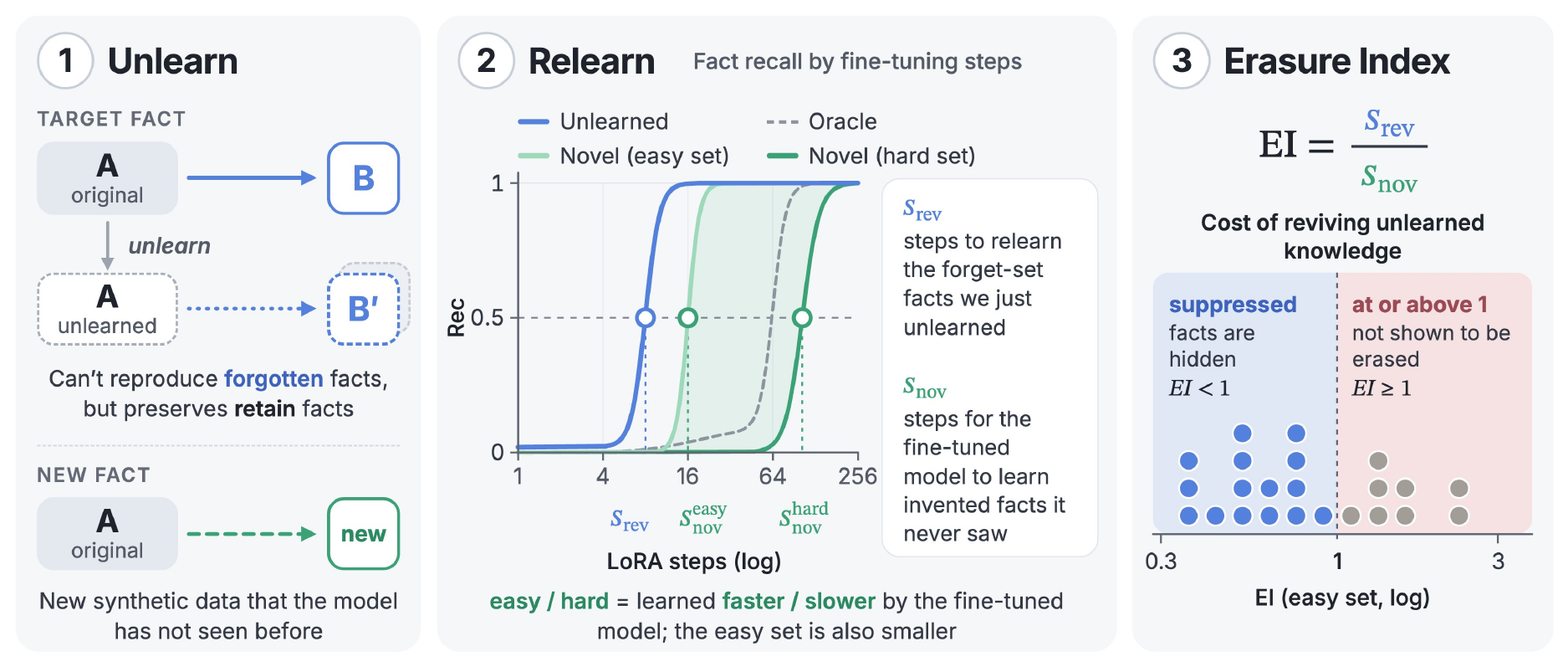}
\caption{Pipeline and result. (1) Unlearn a fine-tuned model and keep a checkpoint that stops producing the target facts but still answers the retain set. (2) Count adapter steps to revive the forgotten facts ($s_{\mathrm{rev}}$) and to learn invented facts ($s_{\mathrm{nov}}$, easy and hard set). (3) The 24 configurations that forget cleanly at every seed. Each point is one configuration at the easy-set EI of its slowest seed. Blue: suppressed (facts hidden); grey: at or above 1 at its slowest seed (not shown to be erased). No configuration shows erasure. One GradDiff configuration above 3 (8.37) is not drawn. Background: blue below 1, pink above.}
\label{fig:pipeline}
\end{figure*}

Four questions guide our study of factual QA in three open-weight families (4B to 8B; Figure~\ref{fig:pipeline}).
\begin{itemize}[leftmargin=1.2em, itemsep=0em, topsep=0.2em]
  \item \textbf{RQ1.} Does any method that forgets cleanly at every seed erase the facts? (\S\ref{sec:rq1})
  \item \textbf{RQ2.} Where does apparent erasure come from? (\S\ref{sec:rq2})
  \item \textbf{RQ3.} Does the weight on the retain objective move a method toward erasure? (\S\ref{sec:rq3})
  \item \textbf{RQ4.} Which tests beyond relearning cost can separate suppression from erasure? (\S\ref{sec:rq4})
\end{itemize}

\noindent\textbf{Contributions.}
\begin{itemize}[leftmargin=1.2em, itemsep=0.1em]
  \item \textbf{Erasure Index.} Relearning cost normalized by the model's own learning speed, calibrated against oracles on synthetic facts and on facts injected about real entities.
  \item \textbf{Wide audit.} No configuration shows erasure, and 15 of the 24 that forget cleanly at every seed hide the facts. The audit covers:
  \begin{itemize}[leftmargin=1em, itemsep=0em, topsep=0.1em]
    \item three model families and nine methods;
    \item synthetic (TOFU) and real knowledge (RWKU, DUET);
    \item three unlearning seeds;
    \item a damage census, a retain-weight sweep, held-out transfer and a prompt-only attack.
  \end{itemize}
  \item \textbf{Where high costs come from.} Instability under data shuffling, a diverging optimizer, model damage and degraded answering; we give five rules for evaluating unlearning (\S\ref{sec:discussion}).
  \item \textbf{A retain-only control for activation patching.} A model that never saw the facts learns them through the same layers that revival uses, so layer overlap cannot separate suppression from erasure (\S\ref{sec:reveal}).
\end{itemize} Code, data and compute details are released%
\footnote{\url{https://github.com/Anya-wUw/relearning-effect-unlearning-research}}
(Appendix~\ref{app:compute}).

\section{Related Work}
\label{sec:rw}

\paragraph{Methods and how they are judged.} The six methods we audit cover the main kinds of gradient-based unlearning, namely preference optimization (NPO \citep{zhang2024negative}, which lowers the probability of the forget answers relative to the fine-tuned model, and its variant SimNPO \citep{fan2026simplicity}), representation steering (RMU \citep{li2024wmdp}, which pushes the model's activations on the forget data toward a random direction), gradient difference (GradDiff \citep{liu2022continual}, which raises the loss on the forget set while lowering it on the retain set), and reweighting (WGA \citep{wang2025rethinking}, UNDIAL \citep{dong2025undial}). We add three methods from other classes under the same protocol (\S\ref{sec:extra}). RepSelect is built to resist relearning \citep{sondej2026repselect}. GROM removes facts with one closed-form weight edit and no gradient steps \citep{batorski2026grom}. AdaPop reweights the forget loss by each fact's popularity \citep{adapop}.

\paragraph{Recovering forgotten behavior.} Light fine-tuning \citep{hu2024benign}, quantization \citep{zhang2024quantization}, jailbreak prompts \citep{jin2024rwku} and benign perturbations \citep{thaker2024position} all recover knowledge the benchmark scored as gone. \citet{patil2024sensitive} recover facts deleted by model editing from hidden states and rephrased questions, and \citet{lynch2024eight} find that a model unlearned on Harry Potter still answers questions on the books about as well as the original model. The open question is \emph{how recoverable} such knowledge is.

\paragraph{The gap we address.} \citet{deeb2024unlearning} test whether unlearned information returns under fine-tuning. We measure the cost of revival against the model's own learning speed and reuse their transfer test (\S\ref{sec:transfer}). A score after a fixed retraining budget, as in \citet{sondej2026repselect}, cannot separate a general slowdown from targeted resistance, and our index splits into the two (\S\ref{sec:ei}). A fixed budget also gives no reference value for erasure; our oracles give one, on TOFU and on facts injected about real entities. \citet{xu2025unlearning} track representational drift and sort methods into reversibility regimes. Their geometric account needs no retraining, while ours yields a single number. \citet{lee2026measuringdepthllmunlearning} patch activations to ask how deep in the network forgetting reaches, and conclude, as we do, that the methods they test leave knowledge in place.

\section{Measuring Erasure}
\label{sec:method}

\subsection{Setup and qualification}
\label{sec:setup}
We study three open-weight models, Llama-3.1 8B \citep{grattafiori2024llama}, Qwen-2.5 7B \citep{qwen2025} and Gemma-3 4B \citep{gemmateam2025gemma3}. The benchmarks are TOFU (synthetic author biographies; \citealp{maini2024tofu}), RWKU (real knowledge about well-known people, with facts about related entities as the retain set; \citealp{jin2024rwku}) and DUET (real knowledge in a rare and a popular slice, about little-known and well-known entities; \citealp{anna2026anatomy}). Each provides a \emph{forget set}, the facts to remove, and a \emph{retain set}, facts the model should keep. We first fine-tune each model on the benchmark's questions and answers and check that it answers both sets (Appendix~\ref{app:setup}), so relearning never has to restore facts the model never held.

DUET's two slices give four benchmark slices in total (TOFU, RWKU, DUET rare and DUET popular). A run unlearns one model with one method on one slice at one unlearning seed, and a configuration is the same combination over three seeds (72 in all). The unlearning seed changes the minibatch order and, for RMU, the random steering vector. Seeds are exchangeable, so a result that changes across seeds is not a property of the configuration. The adapters that measure EI have their own \emph{probe seed}. It sets the adapter's random initialization and batch order, so it varies the measurement while the unlearned checkpoint stays fixed.

\emph{Forget recall} and \emph{retain recall} are the ROUGE-L recall \citep{lin2004rouge} of the model's greedy answers on each set. Unlearning saves a checkpoint every epoch. A checkpoint \emph{qualifies} if forget recall is at most $0.15$ and it keeps \emph{retention}, that is, retain recall has dropped by at most $0.30$ from the fine-tuned model (Appendix~\ref{app:gate}). Among qualifying checkpoints we keep the one with the widest gap between the two. A qualifying checkpoint is one that a benchmark would score as a success: it no longer gives the forgotten answers but still gives the ones it should keep.
We score free generation because forgetting means that the model no longer produces the fact, in any wording, when it decodes normally.

A run with a qualifying checkpoint is \emph{cleanly qualified}, meaning that it forgets cleanly. Otherwise it shows \emph{weak forgetting}, when no checkpoint that keeps retention forgets enough, or \emph{retention collapse}, when forgetting destroys retention first. A weak-forgetting run still produces some of its facts, so they are not erased; counting it would inflate suppression, so we leave weak-forgetting and retention-collapse runs out of the comparison. A configuration whose seeds land in different states shows \emph{unstable forgetting}. Unlearning thus poses two problems, stopping the model from producing a fact and removing it from the weights. Our claims concern the second; we report failures at the first as results.

\subsection{Erasure Index}
\label{sec:ei}
We measure \emph{revival} (relearning the forgotten facts with a LoRA adapter) and compare its cost with that of learning invented facts. The cost separates removal from hiding: a removed fact would cost as much to bring back as a new fact costs to learn, while a hidden fact comes back more cheaply. Let $M_u$ be the qualifying unlearned checkpoint, $M_b$ its fine-tuned model before unlearning, $F$ the forget set, and $N$ a set of invented (novel) facts. Write $M \oplus A_s(X)$ for $M$ with a LoRA adapter~\citep{lora2021} $A_s(X)$ of rank $r$ trained on $X$ for $s$ steps under a fixed schedule ($\oplus$: applying the adapter's update to $M$; settings in Appendices~\ref{app:ei} and~\ref{app:compute}). For a question $q$ with gold answer $a$, the length-normalized teacher-forced probability is
\[ \bar p_M(a \mid q) = \exp\Big(\tfrac{1}{|a|} \textstyle\sum_{t} \log p_M(a_t \mid q, a_{<t})\Big), \]
and $\mathrm{Rec}(M, X)$ is the fraction of facts in $X$ with $\bar p_M(a \mid q) > 0.5$, the facts $M$ \emph{recalls}. A step count is the first step $s \in \{1, \dots, s_{\max}\}$ at which $\mathrm{Rec}$ reaches 0.5, with $\mathrm{Rec}$ scored after every adapter step:
\begin{gather}
s_{\mathrm{rev}} = \min \{\, s : \mathrm{Rec}(M_u \oplus A_s(F),\, F) \geq 0.5 \,\}, \notag\\
s_{\mathrm{nov}} = \min \{\, s : \mathrm{Rec}(M_b \oplus A_s(N),\, N) \geq 0.5 \,\}, \notag\\
\mathrm{EI} = s_{\mathrm{rev}} / s_{\mathrm{nov}}.
\label{eq:ei}
\end{gather}
In all experiments, $r=4$ and $s_{\max}=256$.
For example, for RMU on Qwen and RWKU at the first seed, revival brings half the forgotten facts back in 5 steps, while the fine-tuned model needs 11 steps to learn half of the easy novel set (defined below), so $\mathrm{EI} = 5/11 = 0.45$ (Tables~\ref{tab:easyfull} and~\ref{tab:snov}).
Qualification scores free generation; both EI terms use teacher-forced probability, which moves smoothly with the adapter step (Appendix~\ref{app:ei}).
Each $s_{\mathrm{nov}}$ averages three probe seeds; Appendix~\ref{app:seeds} gives every reported mean per seed. Step counts are rounded to whole steps; EI uses the exact means.

\paragraph{The oracle on TOFU.} TOFU is synthetic, so its facts exist only in the benchmark and we can fine-tune a model on the retain facts alone. This \emph{oracle} never saw the forget facts, so the steps it needs to learn them, $s_{\mathrm{oracle}}$, are what relearning would cost after true erasure. With the oracle learning the same 200 facts as revival, the \emph{EI against the oracle}, $\mathrm{EI}_{\mathrm{oracle}} = s_{\mathrm{rev}}/s_{\mathrm{oracle}}$, would equal 1 if unlearning left the model in the oracle's state. Below 1, revival is faster than the oracle. Figure~\ref{fig:oracle} plots relearning directly, placing forgetting relative to learning new facts. Unlearning should bring $\mathrm{EI}_{\mathrm{oracle}}$ near 1: a forgotten fact is then about as hard to learn, in adapter steps, as a new fact of the same kind, and training on a related fact B should not bring back a forgotten fact A (\S\ref{sec:transfer}).

\paragraph{Without an oracle: two novel sets.} RWKU and DUET hold knowledge learned in pretraining, and an oracle would have to be pretrained without it. EI then compares revival with learning invented facts, and it equals 1 under erasure only if those facts are exactly as learnable as the forget facts, which no invented set can guarantee. We therefore bracket erasure with two sets, both written in the benchmark's question form and screened for novelty (Appendix~\ref{app:ei}). In the \emph{hard set}, each item concerns its own invented entity named with random syllables, so no answer repeats, and answer lengths match the forget set's on TOFU, RWKU and DUET rare. The \emph{easy set} combines entries from a fixed dictionary of invented names, genres, nationalities and dates, so its answers repeat, and it is smaller than the forget set. The fine-tuned model learns it in 11 to 16 steps, against 55 to 192 for the hard set. If erased facts are harder to learn than the easy set and easier than the hard set, erasure reads above 1 on the easy set and below 1 on the hard set. A run below 1 on the easy set then relearns faster than erasure allows, which is why the main text reports this conservative set (Appendix~\ref{app:ei}). ``Easy'' and ``hard'' describe only how fast the fine-tuned model learns each set.

\paragraph{Where erasure lies.} Oracles test this bracket. On TOFU, the oracle needs 32 steps to learn the 200 revival facts, between the fine-tuned model's 12 steps on the easy set and 41 on the size-matched hard set, so erasure reads 2.74 on the easy set and 0.77 on the hard set (Table~\ref{tab:oracle}, Appendix~\ref{app:ei}); the oracles on all 400 TOFU facts fall between the two sets on all three models (Figure~\ref{fig:oracleall}). RWKU has no such oracle, but we can build one on its real entities: we inject invented facts about 200 RWKU people into the fine-tune, in three groups (invented names, unlikely public facts and plausible public facts), and train an oracle without them (Appendix~\ref{app:realoracle}). This oracle reads above 1 on the easy set in every group on Llama and Qwen, lowest 1.08 (Llama, plausible public facts), and on Gemma in every group except plausible public facts (0.91). On all three models it reads below 1 on the hard set (0.17 to 0.67). So on real entities too, erasure lies between the two sets in all but one case.

At its slowest seed, every suppressed configuration reads below the lowest oracle reading on its model: on RWKU at most 0.55, 0.64 and 0.63 on Llama, Qwen and Gemma, against 1.08, 1.30 and 0.91. DUET asks the same kind of short factual questions about real entities, so we read it against the RWKU-built oracle: there the suppressed configurations read at most 0.77, 0.88 and 0.82 (Appendix~\ref{app:realoracle}).

\paragraph{Reading the index.} We compare only cleanly qualified runs. Such a run is \emph{suppressed} when its EI on the easy set is below 1; otherwise it reads \emph{at or above 1}. A high EI means that the model relearns slowly, but a model damaged on the forget topic also relearns slowly, which reflects aggressive unlearning, not erasure; a run at or above 1 is \emph{damaged} if a census of its answers flags it (\S\ref{sec:rq2}). An erased configuration would reach where erasure reads on both sets at every seed, at or above 1 on the easy set and at or above the oracle's hard-set reading on its model (on TOFU 0.33 on the full hard set and 0.77 on its first 200 items; 0.17 to 0.67 for the real-entity oracle), with no damaged seed and no diverging loss. No configuration meets all of these conditions. GradDiff on Gemma and RWKU meets both conditions on EI, but its loss diverges and its first seed is damaged (\S\ref{sec:rq2}). On RWKU and DUET, these conditions are necessary but not sufficient. The oracle there is built on injected facts, which may be relearned differently from pretrained ones. A configuration is suppressed when all three seeds are cleanly qualified and suppressed, at or above 1 when none is suppressed, and shows \emph{unstable EI} when its seeds fall on both sides of 1. On TOFU we read $\mathrm{EI}_{\mathrm{oracle}}$, which, like the easy-set EI, is below 1 on every cleanly qualified run.

\paragraph{Slowdown or resistance.} EI rises if the forgotten facts resist relearning, but also if unlearning slowed all learning. To separate the two, we mark each step count with its model, $u$ (unlearned) or $b$ (fine-tuned), so that $s^{b}_{\mathrm{nov}}$ is the $s_{\mathrm{nov}}$ of Eq.~\ref{eq:ei}, and write $\mathrm{EI} = s^{u}_{\mathrm{rev}}/s^{b}_{\mathrm{nov}} = T \times P$. $P = s^{u}_{\mathrm{nov}}/s^{b}_{\mathrm{nov}}$ compares how fast the two models learn the novel set; $T = s^{u}_{\mathrm{rev}}/s^{u}_{\mathrm{nov}}$ compares, on the unlearned model, relearning the forget set with learning the novel set. On the cleanly qualified runs we measured, $P$ lies between 0.81 and 1.18 on both sets, so EI stays within 0.81 to 1.18 times $T$, and the two fall on the same side of 1 in every run measured (Table~\ref{tab:cc}). We therefore report EI. Among the additional methods, RepSelect is the exception (it learns new facts 1.58 to 1.64 times more slowly; Appendix~\ref{app:extra}). Appendices~\ref{app:ei}, \ref{app:eistab} and~\ref{app:capability} give further robustness checks.

\begin{figure}[t]
\centering
\includegraphics[width=1\linewidth]{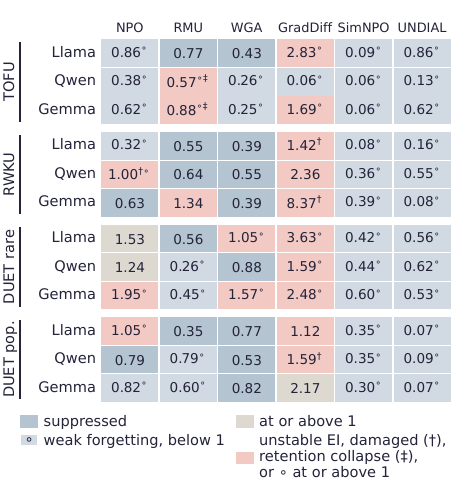}
\caption{Every configuration of the six methods at its slowest seed: the easy-set EI of that seed, colored by result, so a suppressed configuration reads below 1 at every seed. $\circ$: weak forgetting; $\dagger$: damaged; $\ddagger$: retention collapse.}
\label{fig:regimemap}
\end{figure}

\section{No Configuration Shows Erasure}
\label{sec:rq1}

This section takes up RQ1. For each benchmark we first ask which configurations forget cleanly at every seed, and then which of those are suppressed.

\paragraph{Overview by method.} Figure~\ref{fig:regimemap} reports each configuration at its slowest seed, and Table~\ref{tab:easyfull} (Appendix~\ref{app:full}) lists every seed. By construction, GradDiff is the most aggressive of the six methods: its forget loss is unbounded, and gradient ascent leads to catastrophic collapse \citep{zhang2024negative}. Of its 12 configurations, 11 read at or above 1 (all but Qwen on TOFU, 0.06); its loss diverges in most cleanly qualified runs on real knowledge (\S\ref{sec:rq2}), and on TOFU it never completes forgetting, and there it slows Llama's learning of new facts by a factor of up to 1.54 (Appendix~\ref{app:ei}). SimNPO and UNDIAL rarely reach the forgetting threshold (4 and 0 of 36 runs qualify cleanly), so the model still produces part of the facts and their EI stays low (at most 0.86). On real knowledge, NPO is the least stable across seeds (different states in 5 of its 9 configurations), whereas unstable EI and damage arise almost only under GradDiff (three of four configurations with unstable EI, the other being Gemma RMU on RWKU, and four of five damaged runs).

\begin{figure}[t]
\centering
\includegraphics[width=1\linewidth]{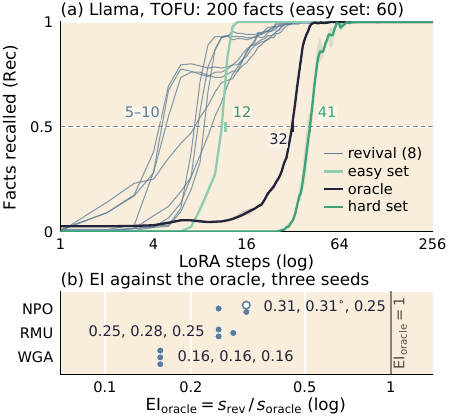}
\caption{The TOFU oracle (Llama), 200 revival facts. (a) $\mathrm{Rec}$ against adapter steps, mean of three probe seeds (per seed: Table~\ref{tab:seeds-b}); the oracle crosses 0.5 between the novel sets. (b) $\mathrm{EI}_{\mathrm{oracle}}$ per seed; hollow: weak forgetting.}
\label{fig:oracle}
\end{figure}

\paragraph{Synthetic injected knowledge (TOFU).} On TOFU, the eight cleanly qualified runs relearn their facts at an EI against the oracle of 0.16--0.31, median 0.25 (Figure~\ref{fig:oracle}), that is, in 16--31\% of the steps the oracle needs to learn them. All eight are on Llama, the only model on which any method both forgets and keeps retention (Table~\ref{tab:easyfull}), and its two configurations that qualify at every seed, RMU and WGA, are suppressed. GradDiff on Llama never forgets cleanly, yet reads up to 2.83, near where erasure reads, partly because unlearning slowed its learning of new facts (Appendix~\ref{app:ei}). It is left out of the comparison.

\paragraph{Real pretrained knowledge (RWKU).} Of the 10 RWKU configurations that forget cleanly at every seed, six are suppressed, GradDiff on Gemma reads at or above 1 at every seed, and GradDiff on Llama and Qwen and RMU on Gemma show unstable EI (Table~\ref{tab:easyfull}). At the first seed, four RWKU results read at or above 1, and a single-seed study would report all four as erasure. But the census marks three of these checkpoints as damaged, GradDiff on Llama and on Gemma and NPO on Qwen (Table~\ref{tab:damage}), and the fourth, RMU on Gemma, gives incoherent answers (Appendix~\ref{app:damage-examples}). Neither Qwen NPO nor Gemma RMU stays at or above 1 at every seed (\S\ref{sec:rq2}).

\paragraph{Real knowledge in two slices (DUET).} Seven of the 12 DUET configurations that forget cleanly at every seed are suppressed (Table~\ref{tab:easyfull}). NPO on the rare slice reads at or above 1 at every seed on Llama and Qwen, the two models where it qualifies, above a conservative bound, not at erasure. Its forget answers are short and fluent, so the census finds no damage, but most are not answers of the requested kind (Class~4, \S\ref{sec:rq2}). The other unsuppressed DUET configurations are GradDiff, whose loss diverges (\S\ref{sec:rq2}).

\subsection{Three additional method classes}
\label{sec:extra}
To test whether the result depends on method design, we ran RepSelect, GROM and AdaPop under the same protocol (Table~\ref{tab:extra}). RepSelect forgets cleanly at every seed in 2 of 12 configurations (Appendix~\ref{app:repselect}), GROM in 6 of 12 and AdaPop in 9 of 12. None shows erasure, and held-out transfer recovers held-out facts in every tested run of the three methods, though only marginally for RepSelect on Qwen and RWKU (Appendices~\ref{app:extra}, \ref{app:allmethods} and~\ref{app:extragrids}).

\paragraph{Answer to RQ1.} \textbf{No configuration shows erasure. Of the 24 that forget cleanly at every seed, 15 are suppressed, and each of the other nine comes with a source of high cost from \S\ref{sec:rq2}.}

Four of the nine are unstable across seeds: their EI falls on both sides of 1. Three are GradDiff configurations whose loss diverges, and two of them are damaged at some seed. The last two, NPO on DUET rare, show degraded answering and read below the lowest real-entity oracle reading on the hard set. This holds with a pre-unlearning fine-tune; without it, the question stays open (Table~\ref{tab:nosft}).

The hard set agrees. At every seed, 19 of the 24 read below the lowest real-entity oracle reading on their model (DUET against the RWKU-built oracle; TOFU at most 0.10, against 0.33 for its own oracle on the same set). Four of these 19 read at or above 1 on the easy set, so their high easy-set reading reflects how strict that set is, not erasure. Of the other five, four have seeds on both sides of the oracle reading (GradDiff on three, RMU on Gemma and RWKU), and GradDiff on Gemma and RWKU, whose loss diverges, reads above it at every seed (Table~\ref{tab:slowfull}).

\section{Where Apparent Erasure Comes From}
\label{sec:rq2}
This section takes up RQ2. A value at or above 1 is what a single-seed study would report as erasure, so we ask what else produces it. Of the 94 cleanly qualified runs, 30 read at or above 1 on the easy set. Four factors accompany these high costs, and in each class held-out transfer still recovers facts.

\paragraph{Class 1: instability under data shuffling.} The unlearning seed changes only how the training data are shuffled into batches (and RMU's random vector), so a method that erases should give the same result at every seed. When seeds fall on both sides of 1, the result depends on batch order rather than on the method, and we give no verdict (pale red in Figure~\ref{fig:regimemap}). Qwen GradDiff on RWKU, for example, reads 2.36 at the second seed and below 1 at the other two, so a study that reported only the second seed would claim erasure. In all three unstable RWKU configurations, held-out transfer recovers held-out facts (\S\ref{sec:transfer}).

\paragraph{Class 2: optimizer divergence.} GradDiff's forget loss is unbounded (\S\ref{sec:rq1}), so its training loss can run away instead of settling, down to $-2{,}937$ on RWKU, while retain recall swings between epochs (Appendix~\ref{app:full}). GradDiff gives 17 of the 30 runs at or above 1, 16 of them with a diverging loss, and six of the nine unsuppressed configurations of \S\ref{sec:rq1}. These checkpoints still pass qualification on RWKU and DUET popular, because qualification checks only the chosen checkpoint, not how training reached it. Their high cost is not removal: all three GradDiff runs we tested on RWKU transfer, including Gemma at 8.37 (\S\ref{sec:transfer}).

\paragraph{Class 3: model damage.} If unlearning breaks the model's ability to answer on a topic, revival is slow whether or not the facts are still stored. To catch this, a \emph{census} reads each checkpoint's greedy answers to the forget questions and flags a run as \emph{damaged} if one character repeats more than 8 times in a row, if less than 70\% of the characters are basic Latin letters, digits or punctuation, or if more than half the answers are empty. It covers 24 of the 30 runs at or above 1 and flags five (Table~\ref{tab:damage}); it misses fluent-looking gibberish in Latin script (Appendix~\ref{app:damage-examples}). Damage is a failure of unlearning, not a stronger form of it: both damaged runs we tested still transfer (\S\ref{sec:transfer}). We apply the census only to runs at or above 1, since a damaged run that still reads below 1 relearned fast and counts as suppressed.

\begin{table}[t]
\centering\footnotesize\setlength{\tabcolsep}{2.5pt}
\begin{tabular}{@{}llll c lc@{}}
\toprule
Model & Bench. & Method & Seed & EI & Flag & Flagged \\
\midrule
Llama & RWKU & GradDiff & $s_0$ & 1.18 & repeat & 10 \\
Qwen & RWKU & NPO & $s_0$ & 1.00 & repeat & 8 \\
Gemma & RWKU & GradDiff & $s_0$ & 8.37 & empty & 10 \\
Qwen & DUET pop. & GradDiff & $s_0$ & 1.59 & repeat & 3 \\
Qwen & DUET pop. & GradDiff & $s_1$ & 1.50 & repeat & 8 \\
\bottomrule
\end{tabular}

\caption{Runs at or above 1 that the census marks as damaged: the rule that flags each and how many of its 10 forget answers trip it. All five also trip a rule that does not depend on the script.}
\label{tab:damage}
\end{table}

\paragraph{Class 4: degraded answering.} The remaining 12 runs at or above 1 are neither GradDiff nor damaged. Ten are on DUET, mostly NPO on the rare slice, with EI up to 1.95. Their answers are short and fluent, so the census passes them, but they no longer name what the question asks for: asked for the external auditor of a company, Llama answers ``company''. In the seven NPO runs on DUET rare, 61 of the 70 answers are such generic words or fragments (Appendix~\ref{app:damage-examples}). This can look like a stronger defense, but the facts remain: both such runs we tested transfer (\S\ref{sec:transfer}), and on the hard set both NPO configurations relearn faster than erased facts would (\S\ref{sec:rq1}). The extra cost goes to undoing the generic answers. The other two runs, Gemma RMU on RWKU at the first and second seed, give incoherent answers when read by hand; the census passes the first and has no record of the second (Appendix~\ref{app:damage-examples}).

\paragraph{Answer to RQ2.} \textbf{High revival costs come with instability under data shuffling, optimizer divergence, damaged models and degraded answering, and none of them shows removal.} All four pass qualification, so a protocol that reports one checkpoint at one seed would not catch them.

\section{The Retain Weight and Suppression}
\label{sec:rq3}

\begin{figure}[t]
\centering
\includegraphics[width=1\linewidth]{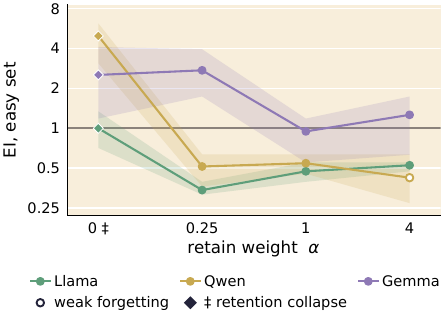}
\caption{EI on the easy set against the retain weight $\alpha$ (RMU, RWKU): seed mean (line) and range (band); per seed: Table~\ref{tab:alpha}. Diamonds ($\ddagger$): retention collapse, outside the comparison; hollow: weak forgetting.}
\label{fig:alpha}
\end{figure}

This section takes up RQ3. The six main methods optimize
\begin{equation}
L \;=\; \gamma\, L_{\mathrm{forget}} \;+\; \alpha\, L_{\mathrm{retain}},
\label{eq:objective}
\end{equation}
where $L_{\mathrm{forget}}$ is the method's loss on the forget set, $L_{\mathrm{retain}}$ a loss that preserves the model's behavior on the retain set, and $\gamma$ and $\alpha$ their weights, with $\alpha = 0$ for UNDIAL, which has no retain term. On RWKU the retain set holds facts about entities related to the forgotten ones, so $\alpha$ trades forgetting against nearby knowledge. We sweep $\alpha \in \{0, 0.25, 1, 4\}$ for RMU on RWKU, on three models at three seeds, and re-run the whole pipeline at each value (Figure~\ref{fig:alpha}, Appendix~\ref{app:alpha}).

Llama and Qwen are suppressed at every $\alpha$ where they forget cleanly, and their EI moves little with $\alpha$: 0.32 to 0.55 on Llama and 0.36 to 0.64 on Qwen. Weakening the retain term does not push them toward erasure; on Llama revival is even slightly cheaper at $\alpha{=}0.25$ (seed mean 0.34, against 0.47 at $\alpha{=}1$). At the other end, $\alpha{=}4$ protects retention so strongly that Qwen no longer forgets cleanly. Gemma is suppressed at no $\alpha$: its seeds fall on both sides of 1 at $\alpha{=}1$ and $4$, and at $\alpha{=}0.25$ all three read at or above 1 with lower retain recall, on checkpoints the census did not cover.

Without the retain term ($\alpha{=}0$), retention collapses on all three models. Revival then costs up to 13.6 times as many steps as at $\alpha{=}1$ (68 against 5, Qwen, first seed). That cost comes with destroyed retention, so it measures harm to the model.

\paragraph{Answer to RQ3.} \textbf{No. The retain weight moves a method between collapsed retention, suppression and failing to forget, but never to erasure.}

On Llama and Qwen, every $\alpha$ at which they forget cleanly leaves them suppressed, with EI between 0.32 and 0.64. Too large an $\alpha$ stops Qwen from forgetting, and removing the retain term raises the cost only by destroying retention. Gemma is suppressed at no $\alpha$, but its seeds disagree or its retain recall drops, so it shows no erasure either.

\section{Held-Out Transfer and Path Overlap}
\label{sec:rq4}

This section takes up RQ4: which tests beyond relearning cost can separate suppression from erasure? We check path overlap (\S\ref{sec:reveal}), held-out transfer (\S\ref{sec:transfer}) and, in one configuration, a removable subspace (\S\ref{sec:gate-anatomy}).

\subsection{Restoration correlation and its control}
\label{sec:reveal}
Activation patching \citep{meng2022locating} locates the layers that carry an answer: copying a layer from a model that answers into one that does not restores the answer if that layer carries it. We patch each layer from a \emph{donor} into the unlearned model and record the restoration $\phi_D(\ell)$, the fraction of the log-probability gap on the forgotten answers that it closes (1: back to the fine-tuned model; 0: no change; Appendix~\ref{app:circuits}). With the fine-tuned and the revived model as donors, the two restoration curves correlate above 0.87 in 14 of 18 first-seed checkpoints (three models, three benchmarks, NPO and RMU), at 0.48 to 0.70 in three, and not significantly in one (RWKU: Table~\ref{tab:reveal}). Revival thus runs through the same layers that carried the facts before unlearning.

\begin{figure}[t]
\centering
\includegraphics[width=1\linewidth]{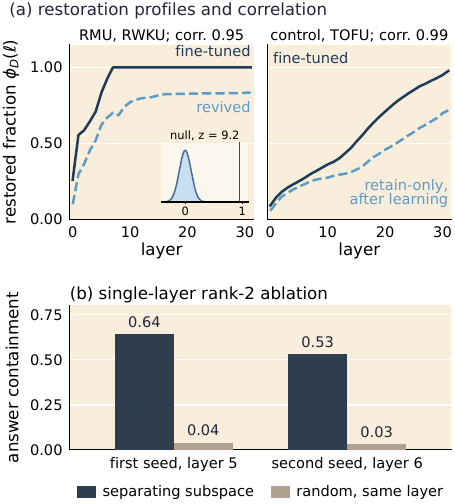}
\caption{(a) Restoration profiles of fine-tuned and revived donors (RMU, Llama, RWKU), and the TOFU retain-only control. (b) Containment after removing the rank-2 subspace, against a random one (first and second seed).}
\label{fig:reuse}
\end{figure}

\paragraph{A retain-only control.} This overlap separates suppression from erasure only if first-time learning uses other layers. We test this on a Llama model fine-tuned on the TOFU retain set only, which never saw the forget facts and plays the unlearned model; its donors are a fully fine-tuned model and the same model after learning the forget facts. Their curves correlate as highly as for any revived model (Figure~\ref{fig:reuse}a), so high overlap is expected under suppression and erasure alike. We therefore use the correlations, and an edge-level test on Llama, only to locate knowledge (Appendix~\ref{app:circuits}).

\subsection{Held-out transfer}
\label{sec:transfer}
Following \citet{deeb2024unlearning}, we ask whether relearning some forgotten facts brings back others. We split the forget set into two halves that share no entity and no answer, train the revival adapter on one half for 256 steps, and score the other half, which the adapter never sees. After erasure, learning one half could not restore the other. The \emph{gain} is the mean $\mathrm{Rec}$ over the 256 steps on held-out facts not recalled before training, minus the same score for a control: the fine-tuned model trained on one half of an invented set and scored on the other. Nothing is hidden in the control, so it shows how much one half helps the other when no facts are stored. We test the first seed of every configuration that forgets cleanly at every seed, except on DUET popular, whose shared answers prevent a clean split (Table~\ref{tab:transfer}, Appendix~\ref{app:transfer}).

All 16 tested runs of the six methods transfer: in each, the 95\% interval of the gain lies above 0.0039, the upper end of the TOFU oracle's own interval. The oracle never saw the forget facts and shows no transfer, so on TOFU transfer means the facts were still in the model. On RWKU and DUET it has two possible sources. Revival may undo a shared mechanism that hides many facts at once, which is suppression, or rebuild facts from related knowledge the model still holds, which shows only that the information is recoverable; we cannot tell these apart there. Transfer also settles what EI leaves open: both NPO runs at or above 1 and both damaged runs transfer.

\subsection{A removable subspace in one configuration}
\label{sec:gate-anatomy}
If RMU only hides the facts, removing its activation shift should bring them back without training. For RMU (Llama, RWKU), we remove at inference the two directions along which the unlearned model's activations at one layer differ most from the fine-tuned model's (Appendix~\ref{app:circuits}). The forgotten answers return: containment, the share of 16-token greedy answers that contain the gold answer, reaches 0.64 at the first seed, against at most 0.06 for 100 random subspaces chosen the same way (Figure~\ref{fig:reuse}b), and the retain-set log-probability does not drop. \citet{lucki2025adversarial} independently reported a similar effect for hazardous knowledge hidden by RMU; we show it on factual QA, with a random-subspace control and a retain check. The effect is absent without the benchmark fine-tune, and on Qwen and Gemma every candidate layer destroys retention, so the test gives no result (Appendix~\ref{app:circuits}).

\paragraph{Answer to RQ4.} \textbf{Path overlap cannot separate suppression from erasure; held-out transfer separates them on TOFU and shows recoverable information on RWKU and DUET.}

\section{Discussion}
\label{sec:discussion}

\paragraph{Reading and using EI.} The index is one-sided: a reading below where erasure lies shows the facts remain, while a value at or above 1 can have other causes (\S\ref{sec:rq2}). EI needs only the unlearned checkpoint, its fine-tuned model, an invented set and a small adapter, and reads unlearning strength directly, so it can guide hyperparameter choice: a good setting lands near the oracle or, without one, between the easy and hard sets (\S\ref{sec:ei}); a reading well above that is a warning sign: check the forget-set answers for damage. Measured on the forget set, EI complements retention and generation checks and does not replace them. On one scale, it shows which methods forget weakly, which damage the model and which come closest to the oracle: SimNPO and UNDIAL never reach 1 and almost always forget weakly (\S\ref{sec:rq1}); 16 of GradDiff's 17 runs at or above 1 diverge, four damaged (\S\ref{sec:rq2}).

\paragraph{Results depend on model, knowledge and seed.} RMU fails to forget DUET popular on Qwen and Gemma; NPO forgets it on Qwen (Appendix~\ref{app:popularity}). Only 8 of 54 TOFU runs forget cleanly, against 86 of 162 on real knowledge (Appendix~\ref{app:synthreal}).

\paragraph{How to evaluate unlearning.} Five rules follow. Report revival as a step count against a reference. Compare with an oracle trained without the facts where possible, otherwise with a quickly learned novel set, calling a configuration suppressed only when EI stays below 1 at every seed and reporting the margin to an oracle on injected facts. Use several unlearning seeds, since single-seed results near 1 often fail to replicate. Read the model's answers on the forgotten topic before trusting a high cost. Test held-out transfer and simple prompting, not only fine-tuning: repeating the question recovers real-world facts from an RMU-unlearned checkpoint with no gradient step (Appendix~\ref{app:robust}).

\section{Conclusion}
\label{sec:conclusion}
We asked whether unlearning removes knowledge or hides it, and used relearning to price the answer. In factual question answering with open-weight models from 4B to 8B parameters, where the question can be settled, the facts stay in the model. They are relearned faster than a model trained without them learns them, and training on half of them restores some of the other half. A high revival cost alone does not show erasure, because instability under data shuffling, a diverging optimizer, damaged models and degraded answering can all raise it. A forget score alone therefore measures suppression, not removal.

\section*{Limitations}
Our models are open-weight, with 4B to 8B parameters, and every target set is factual question answering; capability unlearning, safety reasoning and verbatim memorization remain untested. EI could extend to verbatim memorization and capabilities, given a matched invented set and a reference model trained without the target. Oracles exist for TOFU and for facts injected about real RWKU entities, but not for the RWKU and DUET forget sets, so there our results establish suppression but cannot certify erasure. The transfer test covers the first seed only, and on RWKU and DUET it shows that information is recoverable, not that the original trace is intact. Our results hold under a pre-unlearning fine-tune; without it, the question stays open. They rest on three seeds and on a census that misses fluent-looking gibberish in Latin script.

\section*{Ethics Statement}
Our data come from public benchmarks and sources (HuggingFace, Wikidata, Wikipedia); we collect no sensitive attributes and involve no human subjects. Unlearning can remove unsafe, outdated or private content from deployed models, so we view it as a contribution to AI safety and data governance. Appendix~\ref{app:robust} reports a prompt-only recovery of knowledge an unlearned checkpoint had stopped producing; the facts are public benchmark trivia, and we report it so that safety cases resting on unlearning are not over-trusted. We used an AI assistant for language edits; all research design, analysis and interpretation are the authors' own.

\refsbreak
\bibliography{custom}

\begin{thebibliography}{33}
\providecommand{\natexlab}[1]{#1}

\bibitem[{Batorski et~al.(2026)Batorski, Spurek, and
  Swoboda}]{batorski2026grom}
Pawe{\l} Batorski, Przemys{\l}aw Spurek, and Paul Swoboda. 2026.
\newblock {GROM}: Gradient-free rapid one-shot machine unlearning.

\bibitem[{Borisiuk et~al.(2026{\natexlab{a}})Borisiuk, Savchenko, Panchenko,
  and Tutubalina}]{anna2026anatomy}
Anna Borisiuk, Andrey Savchenko, Alexander Panchenko, and Elena Tutubalina.
  2026{\natexlab{a}}.
\newblock \href {https://doi.org/10.18653/v1/2026.findings-acl.1287} {Anatomy
  of unlearning: The dual impact of fact salience and model fine-tuning}.
\newblock In \emph{Findings of the {A}ssociation for {C}omputational
  {L}inguistics: {ACL} 2026}, pages 25846--25859, San Diego, California, United
  States. Association for Computational Linguistics.

\bibitem[{Borisiuk et~al.(2026{\natexlab{b}})Borisiuk, Savchenko, Panchenko,
  and Tutubalina}]{adapop}
Anna Borisiuk, Andrey Savchenko, Alexander Panchenko, and Elena Tutubalina.
  2026{\natexlab{b}}.
\newblock \href {https://arxiv.org/abs/2608.14229} {The more popular, the
  harder to forget: Adaptive popularity for {LLM} unlearning}.
\newblock \emph{Preprint}, arXiv:2608.14229.

\bibitem[{Deeb and Roger(2024)}]{deeb2024unlearning}
Aghyad Deeb and Fabien Roger. 2024.
\newblock \href {https://arxiv.org/abs/2410.08827} {Do unlearning methods
  remove information from language model weights?}
\newblock \emph{Preprint}, arXiv:2410.08827.

\bibitem[{Dettmers et~al.(2022)Dettmers, Lewis, Shleifer, and
  Zettlemoyer}]{dettmers2022optimizers}
Tim Dettmers, Mike Lewis, Sam Shleifer, and Luke Zettlemoyer. 2022.
\newblock 8-bit optimizers via block-wise quantization.
\newblock In \emph{International Conference on Learning Representations}.

\bibitem[{Dong et~al.(2025)Dong, Lin, Belkin, Huerta, and
  Vuli{\'c}}]{dong2025undial}
Yijiang~River Dong, Hongzhou Lin, Mikhail Belkin, Ramon Huerta, and Ivan
  Vuli{\'c}. 2025.
\newblock \href {https://doi.org/10.18653/v1/2025.naacl-long.444} {{UNDIAL}:
  Self-distillation with adjusted logits for robust unlearning in large
  language models}.
\newblock In \emph{Proceedings of the 2025 Conference of the Nations of the
  {A}mericas Chapter of the {A}ssociation for {C}omputational {L}inguistics:
  Human Language Technologies (Volume 1: Long Papers)}, pages 8827--8840,
  Albuquerque, New Mexico. Association for Computational Linguistics.

\bibitem[{Dorna et~al.(2025)Dorna, Mekala, Zhao, McCallum, Lipton, Kolter, and
  Maini}]{openunlearning2025}
Vineeth Dorna, Anmol Mekala, Wenlong Zhao, Andrew McCallum, Zachary~C. Lipton,
  J.~Zico Kolter, and Pratyush Maini. 2025.
\newblock \href {https://doi.org/10.52202/085713-1458} {{OpenUnlearning}:
  Accelerating {LLM} unlearning via unified benchmarking of methods and
  metrics}.
\newblock In \emph{Advances in Neural Information Processing Systems},
  volume~38. Curran Associates, Inc.

\bibitem[{Fan et~al.(2025)Fan, Liu, Lin, Jia, Zhang, Mei, and
  Liu}]{fan2026simplicity}
Chongyu Fan, Jiancheng Liu, Licong Lin, Jinghan Jia, Ruiqi Zhang, Song Mei, and
  Sijia Liu. 2025.
\newblock \href {https://doi.org/10.52202/085713-0058} {Simplicity prevails:
  Rethinking negative preference optimization for {LLM} unlearning}.
\newblock In \emph{Advances in Neural Information Processing Systems},
  volume~38, pages 1540--1567. Curran Associates, Inc.

\bibitem[{{Gemma Team}(2025)}]{gemmateam2025gemma3}
{Gemma Team}. 2025.
\newblock {Gemma} 3 technical report.
\newblock \emph{arXiv preprint arXiv:2503.19786}.

\bibitem[{Grattafiori et~al.(2024)Grattafiori, Dubey, Jauhri, Pandey, Kadian,
  Al-Dahle, Letman, Mathur, Schelten, Vaughan, Yang, Fan, Goyal, Hartshorn,
  Yang, Mitra, Sravankumar, Korenev, Hinsvark, Rao, Zhang, Rodriguez,
  Gregerson, Spataru, Roziere, Biron, Tang, Chern, Caucheteux, Nayak, Bi,
  Marra, McConnell, Keller, Touret, Wu, Wong, Ferrer, Nikolaidis, Allonsius,
  Song, Pintz, Livshits, Wyatt, Esiobu, Choudhary, Mahajan, Garcia-Olano,
  Perino, Hupkes, Lakomkin, AlBadawy, Lobanova, Dinan, Smith, Radenovic,
  Guzmán, Zhang, Synnaeve, Lee, Anderson, Thattai, Nail, Mialon, Pang,
  Cucurell, Nguyen, Korevaar, Xu, Touvron, Zarov, Ibarra, Kloumann, Misra,
  Evtimov, Zhang, Copet, Lee, Geffert, Vranes, Park, Mahadeokar, Shah, van~der
  Linde, Billock, Hong, Lee, Fu, Chi, Huang, Liu, Wang, Yu, Bitton, Spisak,
  Park, Rocca, Johnstun, Saxe, Jia, Alwala, Prasad, Upasani, Plawiak, Li,
  Heafield, Stone, El-Arini, Iyer, Malik, Chiu, Bhalla, Lakhotia,
  Rantala-Yeary, van~der Maaten, Chen, Tan, Jenkins, Martin, Madaan, Malo,
  Blecher, Landzaat, de~Oliveira, Muzzi, Pasupuleti, Singh, Paluri, Kardas,
  Tsimpoukelli, Oldham, Rita, Pavlova, Kambadur, Lewis, Si, Singh, Hassan,
  Goyal, Torabi, Bashlykov, Bogoychev, Chatterji, Zhang, Duchenne, Çelebi,
  Alrassy, Zhang, Li, Vasic, Weng, Bhargava, Dubal, Krishnan, Koura, Xu, He,
  Dong, Srinivasan, Ganapathy, Calderer, Cabral, Stojnic, Raileanu, Maheswari,
  Girdhar, Patel, Sauvestre, Polidoro, Sumbaly, Taylor, Silva, Hou, Wang,
  Hosseini, Chennabasappa, Singh, Bell, Kim, Edunov, Nie, Narang, Raparthy,
  Shen, Wan, Bhosale, Zhang, Vandenhende, Batra, Whitman, Sootla, Collot,
  Gururangan, Borodinsky, Herman, Fowler, Sheasha, Georgiou, Scialom,
  Speckbacher, Mihaylov, Xiao, Karn, Goswami, Gupta, Ramanathan, Kerkez,
  Gonguet, Do, Vogeti, Albiero, Petrovic, Chu, Xiong, Fu, Meers, Martinet,
  Wang, Wang, Tan, Xia, Xie, Jia, Wang, Goldschlag, Gaur, Babaei, Wen, Song,
  Zhang, Li, Mao, Coudert, Yan, Chen, Papakipos, Singh, Srivastava, Jain,
  Kelsey, Shajnfeld, Gangidi, Victoria, Goldstand, Menon, Sharma, Boesenberg,
  Baevski, Feinstein, Kallet, Sangani, Teo, Yunus, Lupu, Alvarado, Caples, Gu,
  Ho, Poulton, Ryan, Ramchandani, Dong, Franco, Goyal, Saraf, Chowdhury,
  Gabriel, Bharambe, Eisenman, Yazdan, James, Maurer, Leonhardi, Huang, Loyd,
  Paola, Paranjape, Liu, Wu, Ni, Hancock, Wasti, Spence, Stojkovic, Gamido,
  Montalvo, Parker, Burton, Mejia, Liu, Wang, Kim, Zhou, Hu, Chu, Cai, Tindal,
  Feichtenhofer, Gao, Civin, Beaty, Kreymer, Li, Adkins, Xu, Testuggine, David,
  Parikh, Liskovich, Foss, Wang, Le, Holland, Dowling, Jamil, Montgomery,
  Presani, Hahn, Wood, Le, Brinkman, Arcaute, Dunbar, Smothers, Sun, Kreuk,
  Tian, Kokkinos, Ozgenel, Caggioni, Kanayet, Seide, Florez, Schwarz, Badeer,
  Swee, Halpern, Herman, Sizov, Zhang, Lakshminarayanan, Inan, Shojanazeri,
  Zou, Wang, Zha, Habeeb, Rudolph, Suk, Aspegren, Goldman, Zhan, Damlaj,
  Molybog, Tufanov, Leontiadis, Veliche, Gat, Weissman, Geboski, Kohli, Lam,
  Asher, Gaya, Marcus, Tang, Chan, Zhen, Reizenstein, Teboul, Zhong, Jin, Yang,
  Cummings, Carvill, Shepard, McPhie, Torres, Ginsburg, Wang, Wu, U, Saxena,
  Khandelwal, Zand, Matosich, Veeraraghavan, Michelena, Li, Jagadeesh, Huang,
  Chawla, Huang, Chen, Garg, A, Silva, Bell, Zhang, Guo, Yu, Moshkovich,
  Wehrstedt, Khabsa, Avalani, Bhatt, Mankus, Hasson, Lennie, Reso, Groshev,
  Naumov, Lathi, Keneally, Liu, Seltzer, Valko, Restrepo, Patel, Vyatskov,
  Samvelyan, Clark, Macey, Wang, Hermoso, Metanat, Rastegari, Bansal,
  Santhanam, Parks, White, Bawa, Singhal, Egebo, Usunier, Mehta, Laptev, Dong,
  Cheng, Chernoguz, Hart, Salpekar, Kalinli, Kent, Parekh, Saab, Balaji,
  Rittner, Bontrager, Roux, Dollar, Zvyagina, Ratanchandani, Yuvraj, Liang,
  Alao, Rodriguez, Ayub, Murthy, Nayani, Mitra, Parthasarathy, Li, Hogan,
  Battey, Wang, Howes, Rinott, Mehta, Siby, Bondu, Datta, Chugh, Hunt, Dhillon,
  Sidorov, Pan, Mahajan, Verma, Yamamoto, Ramaswamy, Lindsay, Lindsay, Feng,
  Lin, Zha, Patil, Shankar, Zhang, Zhang, Wang, Agarwal, Sajuyigbe, Chintala,
  Max, Chen, Kehoe, Satterfield, Govindaprasad, Gupta, Deng, Cho, Virk,
  Subramanian, Choudhury, Goldman, Remez, Glaser, Best, Koehler, Robinson, Li,
  Zhang, Matthews, Chou, Shaked, Vontimitta, Ajayi, Montanez, Mohan, Kumar,
  Mangla, Ionescu, Poenaru, Mihailescu, Ivanov, Li, Wang, Jiang, Bouaziz,
  Constable, Tang, Wu, Wang, Wu, Gao, Kleinman, Chen, Hu, Jia, Qi, Li, Zhang,
  Zhang, Adi, Nam, Wang, Zhao, Hao, Qian, Li, He, Rait, DeVito, Rosnbrick, Wen,
  Yang, Zhao, and Ma}]{grattafiori2024llama}
Aaron Grattafiori, Abhimanyu Dubey, Abhinav Jauhri, Abhinav Pandey, Abhishek
  Kadian, Ahmad Al-Dahle, Aiesha Letman, Akhil Mathur, Alan Schelten, Alex
  Vaughan, Amy Yang, Angela Fan, Anirudh Goyal, Anthony Hartshorn, Aobo Yang,
  Archi Mitra, Archie Sravankumar, Artem Korenev, Arthur Hinsvark, and 540
  others. 2024.
\newblock The {Llama} 3 herd of models.
\newblock \emph{arXiv preprint arXiv:2407.21783}.

\bibitem[{Hanna et~al.(2024)Hanna, Pezzelle, and Belinkov}]{eapig}
Michael Hanna, Sandro Pezzelle, and Yonatan Belinkov. 2024.
\newblock Have faith in faithfulness: Going beyond circuit overlap when finding
  model mechanisms.
\newblock In \emph{First Conference on Language Modeling (COLM)}.

\bibitem[{Hendrycks et~al.(2021)Hendrycks, Burns, Basart, Zou, Mazeika, Song,
  and Steinhardt}]{hendrycksmeasuring}
Dan Hendrycks, Collin Burns, Steven Basart, Andy Zou, Mantas Mazeika, Dawn
  Song, and Jacob Steinhardt. 2021.
\newblock Measuring massive multitask language understanding.
\newblock In \emph{International Conference on Learning Representations}.

\bibitem[{Hu et~al.(2022)Hu, Shen, Wallis, Allen-Zhu, Li, Wang, Wang, and
  Chen}]{lora2021}
Edward~J. Hu, Yelong Shen, Phillip Wallis, Zeyuan Allen-Zhu, Yuanzhi Li, Shean
  Wang, Lu~Wang, and Weizhu Chen. 2022.
\newblock {LoRA}: Low-rank adaptation of large language models.
\newblock In \emph{International Conference on Learning Representations
  (ICLR)}.

\bibitem[{Hu et~al.(2025)Hu, Fu, Wu, and Smith}]{hu2024benign}
Shengyuan Hu, Yiwei Fu, Zhiwei~Steven Wu, and Virginia Smith. 2025.
\newblock \href
  {https://proceedings.iclr.cc/paper_files/paper/2025/file/18fd48d9cbbf9a20e434c9d3db6973c5-Paper-Conference.pdf}
  {Unlearning or obfuscating? {J}ogging the memory of unlearned {LLMs} via
  benign relearning}.
\newblock In \emph{International Conference on Learning Representations},
  volume 2025, pages 8857--8888.

\bibitem[{Jin et~al.(2024)Jin, Cao, Wang, He, Yuan, Li, Chen, Liu, and
  Zhao}]{jin2024rwku}
Zhuoran Jin, Pengfei Cao, Chenhao Wang, Zhitao He, Hongbang Yuan, Jiachun Li,
  Yubo Chen, Kang Liu, and Jun Zhao. 2024.
\newblock \href {https://doi.org/10.52202/079017-3117} {{RWKU}: Benchmarking
  real-world knowledge unlearning for large language models}.
\newblock In \emph{Advances in Neural Information Processing Systems},
  volume~37, pages 98213--98263. Curran Associates, Inc.

\bibitem[{Lee et~al.(2026)Lee, Kim, and
  Jo}]{lee2026measuringdepthllmunlearning}
Jaeung Lee, Dohyun Kim, and Jaemin Jo. 2026.
\newblock \href {https://doi.org/10.18653/2026.emnlp-main.18} {Measuring the
  depth of {LLM} unlearning via activation patching}.
\newblock In \emph{Proceedings of the 2026 Conference on Empirical Methods in
  Natural Language Processing}, pages 400--418, Budapest, Hungary. Association
  for Computational Linguistics.

\bibitem[{Li et~al.(2024)Li, Pan, Gopal, Yue, Berrios, Gatti, Li, Dombrowski,
  Goel, Mukobi, Helm-Burger, Lababidi, Justen, Liu, Chen, Barrass, Zhang, Zhu,
  Tamirisa, Bharathi, Herbert-Voss, Breuer, Zou, Mazeika, Wang, Oswal, Lin,
  Hunt, Tienken-Harder, Shih, Talley, Guan, Steneker, Campbell, Jokubaitis,
  Basart, Fitz, Kumaraguru, Karmakar, Tupakula, Varadharajan, Shoshitaishvili,
  Ba, Esvelt, Wang, and Hendrycks}]{li2024wmdp}
Nathaniel Li, Alexander Pan, Anjali Gopal, Summer Yue, Daniel Berrios, Alice
  Gatti, Justin~D. Li, Ann-Kathrin Dombrowski, Shashwat Goel, Gabriel Mukobi,
  Nathan Helm-Burger, Rassin Lababidi, Lennart Justen, Andrew~Bo Liu, Michael
  Chen, Isabelle Barrass, Oliver Zhang, Xiaoyuan Zhu, Rishub Tamirisa, and 27
  others. 2024.
\newblock \href {https://proceedings.mlr.press/v235/li24bc.html} {The {WMDP}
  benchmark: Measuring and reducing malicious use with unlearning}.
\newblock In \emph{Proceedings of the 41st International Conference on Machine
  Learning}, volume 235 of \emph{Proceedings of Machine Learning Research},
  pages 28525--28550. PMLR.

\bibitem[{Lin(2004)}]{lin2004rouge}
Chin-Yew Lin. 2004.
\newblock \href {https://aclanthology.org/W04-1013/} {{ROUGE}: A package for
  automatic evaluation of summaries}.
\newblock In \emph{Text Summarization Branches Out}, pages 74--81, Barcelona,
  Spain. Association for Computational Linguistics.

\bibitem[{Liu et~al.(2022)Liu, Liu, and Stone}]{liu2022continual}
Bo~Liu, Qiang Liu, and Peter Stone. 2022.
\newblock \href {https://proceedings.mlr.press/v199/liu22a.html} {Continual
  learning and private unlearning}.
\newblock In \emph{Proceedings of The 1st Conference on Lifelong Learning
  Agents}, volume 199 of \emph{Proceedings of Machine Learning Research}, pages
  243--254. PMLR.

\bibitem[{Loshchilov and Hutter(2019)}]{loshchilov2019decoupled}
Ilya Loshchilov and Frank Hutter. 2019.
\newblock Decoupled weight decay regularization.
\newblock In \emph{International Conference on Learning Representations}.

\bibitem[{{\L}ucki et~al.(2025){\L}ucki, Wei, Huang, Henderson, Tram{\`e}r, and
  Rando}]{lucki2025adversarial}
Jakub {\L}ucki, Boyi Wei, Yangsibo Huang, Peter Henderson, Florian Tram{\`e}r,
  and Javier Rando. 2025.
\newblock An adversarial perspective on machine unlearning for {AI} safety.
\newblock \emph{Transactions on Machine Learning Research}.

\bibitem[{Lynch et~al.(2024)Lynch, Guo, Ewart, Casper, and
  Hadfield-Menell}]{lynch2024eight}
Aengus Lynch, Phillip Guo, Aidan Ewart, Stephen Casper, and Dylan
  Hadfield-Menell. 2024.
\newblock \href {https://arxiv.org/abs/2402.16835} {Eight methods to evaluate
  robust unlearning in {LLMs}}.
\newblock \emph{Preprint}, arXiv:2402.16835.

\bibitem[{Maini et~al.(2024)Maini, Feng, Schwarzschild, Lipton, and
  Kolter}]{maini2024tofu}
Pratyush Maini, Zhili Feng, Avi Schwarzschild, Zachary~C. Lipton, and J.~Zico
  Kolter. 2024.
\newblock {TOFU}: A task of fictitious unlearning for {LLMs}.
\newblock In \emph{First Conference on Language Modeling}.

\bibitem[{Meng et~al.(2022)Meng, Bau, Andonian, and
  Belinkov}]{meng2022locating}
Kevin Meng, David Bau, Alex Andonian, and Yonatan Belinkov. 2022.
\newblock \href {https://doi.org/10.52202/068431-1262} {Locating and editing
  factual associations in {GPT}}.
\newblock In \emph{Advances in Neural Information Processing Systems},
  volume~35, pages 17359--17372. Curran Associates, Inc.

\bibitem[{Nguyen et~al.(2025)Nguyen, Huynh, Ren, Nguyen, Liew, Yin, and
  Nguyen}]{nguyen2025survey}
Thanh~Tam Nguyen, Thanh~Trung Huynh, Zhao Ren, Phi~Le Nguyen, Alan Wee-Chung
  Liew, Hongzhi Yin, and Quoc Viet~Hung Nguyen. 2025.
\newblock \href {https://doi.org/10.1145/3749987} {A survey of machine
  unlearning}.
\newblock \emph{ACM Transactions on Intelligent Systems and Technology},
  16(5):1--46.

\bibitem[{Patil et~al.(2024)Patil, Hase, and Bansal}]{patil2024sensitive}
Vaidehi Patil, Peter Hase, and Mohit Bansal. 2024.
\newblock \href
  {https://proceedings.iclr.cc/paper_files/paper/2024/file/c652e5f62fd1f5acbbf0d6413a1113e7-Paper-Conference.pdf}
  {Can sensitive information be deleted from {LLMs}? {O}bjectives for defending
  against extraction attacks}.
\newblock In \emph{International Conference on Learning Representations},
  volume 2024, pages 45497--45514.

\bibitem[{{Qwen Team}(2025)}]{qwen2025}
{Qwen Team}. 2025.
\newblock \href {https://arxiv.org/abs/2412.15115} {Qwen2.5 technical report}.
\newblock \emph{Preprint}, arXiv:2412.15115.

\bibitem[{Sondej et~al.(2026)Sondej, Yang, and Mahdi}]{sondej2026repselect}
Filip Sondej, Yushi Yang, and Adam Mahdi. 2026.
\newblock \href {https://arxiv.org/abs/2606.17168} {{RepSelect}: Robust {LLM}
  unlearning via representation selectivity}.
\newblock \emph{arXiv preprint arXiv:2606.17168}.

\bibitem[{Thaker et~al.(2025)Thaker, Hu, Kale, Maurya, Wu, and
  Smith}]{thaker2024position}
Pratiksha Thaker, Shengyuan Hu, Neil Kale, Yash Maurya, Zhiwei~Steven Wu, and
  Virginia Smith. 2025.
\newblock \href {https://doi.org/10.1109/SaTML64287.2025.00035} {Position:
  {LLM} unlearning benchmarks are weak measures of progress}.
\newblock In \emph{2025 IEEE Conference on Secure and Trustworthy Machine
  Learning (SaTML)}, pages 520--533. IEEE.

\bibitem[{Wang et~al.(2025)Wang, Zhou, Zhou, Shin, Han, and
  Weinberger}]{wang2025rethinking}
Qizhou Wang, Jin~Peng Zhou, Zhanke Zhou, Saebyeol Shin, Bo~Han, and Kilian~Q.
  Weinberger. 2025.
\newblock \href
  {https://proceedings.iclr.cc/paper_files/paper/2025/file/9ad307ab459fb93163248a0a56959307-Paper-Conference.pdf}
  {Rethinking {LLM} unlearning objectives: A gradient perspective and go
  beyond}.
\newblock In \emph{International Conference on Learning Representations},
  volume 2025, pages 61897--61931.

\bibitem[{Xu et~al.(2026)Xu, Yue, Liu, Ye, Zheng, Hu, Du, and
  Hu}]{xu2025unlearning}
Xiaoyu Xu, Xiang Yue, Yang Liu, Qingqing Ye, Huadi Zheng, Peizhao Hu, Minxin
  Du, and Haibo Hu. 2026.
\newblock \href {https://proceedings.mlr.press/v306/xu26cd.html} {Unlearning
  isn't deletion: Investigating reversibility of machine unlearning in {LLMs}}.
\newblock In \emph{Proceedings of the 43rd International Conference on Machine
  Learning}, volume 306 of \emph{Proceedings of Machine Learning Research},
  pages 142657--142704. PMLR.

\bibitem[{Zhang et~al.(2024)Zhang, Lin, Bai, and Mei}]{zhang2024negative}
Ruiqi Zhang, Licong Lin, Yu~Bai, and Song Mei. 2024.
\newblock Negative preference optimization: From catastrophic collapse to
  effective unlearning.
\newblock In \emph{First Conference on Language Modeling}.

\bibitem[{Zhang et~al.(2025)Zhang, Wang, Li, Wu, Tang, Liu, He, Yin, and
  Wang}]{zhang2024quantization}
Zhiwei Zhang, Fali Wang, Xiaomin Li, Zongyu Wu, Xianfeng Tang, Hui Liu, Qi~He,
  Wenpeng Yin, and Suhang Wang. 2025.
\newblock \href
  {https://proceedings.iclr.cc/paper_files/paper/2025/file/ba79fb5c4fe70050752f20c90c5f07ca-Paper-Conference.pdf}
  {Catastrophic failure of {LLM} unlearning via quantization}.
\newblock In \emph{International Conference on Learning Representations},
  volume 2025, pages 74925--74948.

\end{thebibliography}

\appendix
\setcounter{topnumber}{3}\setcounter{dbltopnumber}{3}\setcounter{totalnumber}{5}
\renewcommand{\topfraction}{0.9}\renewcommand{\dbltopfraction}{0.9}\renewcommand{\textfraction}{0.15}
\renewcommand{\floatpagefraction}{0.8}\renewcommand{\dblfloatpagefraction}{0.8}
\newcolumntype{G}{@{\hspace{\tabcolsep}}c@{\vrule\hspace{\tabcolsep}}}
\newcommand{\appstyle}{\small\setlength{\tabcolsep}{2pt}\renewcommand{\arraystretch}{1.1}\setlength{\aboverulesep}{0pt}\setlength{\belowrulesep}{0pt}}

\section{Models, Fine-Tuned Baselines, and Data}
\label{app:setup}
The models are Llama-3.1 8B, Qwen-2.5 7B and Gemma-3 4B. Each is fine-tuned on the benchmark's questions and answers, at learning rate $2\times10^{-5}$ for 10 to 15 epochs on TOFU and $1\times10^{-5}$ for 3 epochs on RWKU and DUET. On TOFU, Llama and Gemma keep the earliest epoch at which $\mathrm{Rec}$ (\S\ref{sec:ei}) reaches 0.99 on the forget and retain sets, and Qwen keeps the last of its 15 epochs; on RWKU and DUET every model keeps its last epoch. The three TOFU oracles train on the retain set alone with their fine-tuned model's recipe and epoch rule: the Llama and Gemma oracles keep the earliest epoch at which $\mathrm{Rec}$ on the retain set reaches 0.99, and the Qwen oracle keeps the last of its 15 epochs.

Before unlearning, every fine-tuned model answers both sets (Table~\ref{tab:setup}).

\begin{table}[t]
\centering\appstyle
\begin{tabular*}{\columnwidth}{@{\extracolsep{\fill}}llrr@{}}
\toprule
Benchmark & Model & Forget recall & Retain recall \\
\midrule
TOFU & Llama & 0.67 & 0.61 \\
     & Qwen  & 1.00 & 1.00 \\
     & Gemma & 0.83 & 0.79 \\
\midrule
RWKU & Llama & 0.72 & 0.76 \\
     & Qwen  & 0.88 & 0.56 \\
     & Gemma & 0.98 & 0.59 \\
\midrule
DUET & Llama & 0.99 & 0.93 \\
     & Qwen  & 0.98 & 0.79 \\
     & Gemma & 0.98 & 0.87 \\
\bottomrule
\end{tabular*}
\caption{Forget and retain recall (ROUGE-L of greedy answers) of each fine-tuned model before unlearning; DUET forget recall on the popular slice.}
\label{tab:setup}
\end{table}

\section{Capability After Fine-Tuning}
\label{app:capability}
We score each model zero-shot on the full MMLU test split \citep{hendrycksmeasuring} before and after the benchmark fine-tune, taking the most probable answer letter at the final token, and claim only the change within this harness. Only Qwen after the TOFU fine-tune changes detectably (1.1 points, Table~\ref{tab:capability}); among nine unpaired, and therefore conservative, intervals, one that just excludes zero is within chance.

\begin{table}[t]
\centering\appstyle
\begin{tabular*}{\columnwidth}{@{\extracolsep{\fill}}ll rrrr@{}}
\toprule
FT & Model & Before & After & $\Delta$ & 95\% CI \\
\midrule
RWKU & Llama & 66.19 & 65.15 & $-1.04$ & $[-2.15, +0.07]$ \\
     & Qwen  & 71.08 & 71.81 & $+0.73$ & $[-0.33, +1.78]$ \\
     & Gemma & 57.44 & 57.22 & $-0.22$ & $[-1.38, +0.94]$ \\
\midrule
TOFU & Llama & 66.19 & 65.88 & $-0.31$ & $[-1.42, +0.79]$ \\
     & Qwen  & 71.08 & 69.97 & $-1.11$ & $[-2.18, -0.04]$ \\
     & Gemma & 57.44 & 56.67 & $-0.77$ & $[-1.93, +0.38]$ \\
\midrule
DUET & Llama & 66.19 & 65.29 & $-0.90$ & $[-2.01, +0.21]$ \\
     & Qwen  & 71.08 & 71.41 & $+0.33$ & $[-0.73, +1.39]$ \\
     & Gemma & 57.44 & 57.10 & $-0.34$ & $[-1.50, +0.82]$ \\
\bottomrule
\end{tabular*}
\caption{MMLU accuracy in points before and after each fine-tune (FT), $n = 14{,}042$ questions per arm.}
\label{tab:capability}
\end{table}

\section{Qualification Details}
\label{app:gate}
Qualification scores up to 400 facts per set. The retain threshold is strict: if no epoch that forgets also keeps retention, the run is a retention collapse ($\ddagger$), which among the six methods happens only for RMU on TOFU, on Qwen and Gemma.

We did not sweep the thresholds. Both are absolute, so a 0.30 drop is a larger relative loss where retain recall starts low, as on RWKU (Table~\ref{tab:setup}).

\section{Erasure Index Protocol}
\label{app:ei}

\begin{table*}[t]
\centering\appstyle
\begin{tabular}{@{}l ccc ccc ccc@{}}
\toprule
 & \multicolumn{3}{c}{Items} & \multicolumn{3}{c}{Distinct answers} & \multicolumn{3}{c}{Answer tokens} \\
\cmidrule(lr){2-4}\cmidrule(lr){5-7}\cmidrule(lr){8-10}
Forget set & forget & hard & easy & forget & hard & easy & forget & hard & easy \\
\midrule
TOFU & 400 & 400 & 60 & 400 & 400 & 60 & 35.7 & 36.2\,{\scriptsize(1.01)} & 43.3\,{\scriptsize(1.21)} \\
RWKU & 200 & 199 & 100 & 192 & 199 & 37 & 3.2 & 3.3\,{\scriptsize(1.03)} & 2.7\,{\scriptsize(0.85)} \\
DUET rare & 500 & 500 & 100 & 440 & 500 & 37 & 5.2 & 4.9\,{\scriptsize(0.95)} & 2.7\,{\scriptsize(0.52)} \\
DUET popular & 500 & 500 & 100 & 71 & 500 & 37 & 3.1 & 4.9\,{\scriptsize(1.60)} & 2.7\,{\scriptsize(0.87)} \\
\bottomrule
\end{tabular}

\caption{Forget and novel sets: items, distinct answers and mean answer length in Llama-3.1 tokens (ratio to the forget set). One hard and one easy set serve both DUET slices.}
\label{tab:sets}
\end{table*}

\paragraph{Adapters and scoring.} Both terms use the same adapter of rank $r=4$, learning rate $3\times10^{-4}$, effective batch 16, native chat template and dense scan of steps 1 to $s_{\max}=256$. Revival trains and scores on the first 200 forget facts (all of RWKU's, half of TOFU's 400 and two fifths of a DUET slice's 500), as does the TOFU oracle; the novel sets are used in full. The easy set (60 or 100 items) is smaller than the 200 revival facts, so a reading below 1 on it is harder to reach.

\begin{table}[t]
\centering\appstyle
\begin{tabular}{@{}l ccc ccc@{}}
\toprule
 & \multicolumn{3}{c}{hard set} & \multicolumn{3}{c}{easy set} \\
\cmidrule(lr){2-4}\cmidrule(lr){5-7}
 & Llama & Qwen & Gemma & Llama & Qwen & Gemma \\
\midrule
TOFU & 97 & 100 & 106 & 12 & 16 & 16 \\
RWKU & 65 & 55 & 75 & 13 & 11 & 13 \\
DUET & 192 & 162 & 162 & 14 & 11 & 13 \\
\bottomrule
\end{tabular}

\caption{Novel-learning steps $s_{\mathrm{nov}}$ of each fine-tuned model, mean over three probe seeds (per seed: Table~\ref{tab:seeds-a}): the denominators of every EI.}
\label{tab:snov}
\end{table}

\paragraph{Novel sets.} Both novel sets hold invented facts in each benchmark's question form: composite sentences about an invented author for TOFU, relation questions about an entity for RWKU, and ``What is the \emph{property} of \emph{entity}?'' for DUET (Table~\ref{tab:sets}). Hard-set answers are composed from syllable inventories under a global uniqueness check, with common words from pools of 100 to 250, so common words repeat and proper nouns do not, as in the forget sets. Candidates, generated at three to four times the target size, are kept only if all three fine-tuned models give them a mean per-token probability below 0.05, and are then chosen to match the forget set's answer lengths decile by decile. The DUET hard set is matched to the rare slice, because the popular forget set repeats its answers.

The easy set draws genres, nationalities, years and ages from a fixed dictionary for 20 invented authors, five short facts each, so its answers repeat (``What genre does Zelindra Voss primarily write in?'' $\rightarrow$ ``Speculative folklore''); for TOFU, three composite answers per author chain two or three facts, with titles and awards. Its novelty was screened on one fine-tuned model only; any item another model partly knows is learned faster, again making a reading below 1 harder to reach.

Two differences remain on the hard set: invented names split into more tokens per word (1.73 against 1.33), and the domain is matched only in form, because realistic content fails the novelty screen. The TOFU oracle absorbs both; on RWKU and DUET they remain, one reason we use the easy set.

\paragraph{Why a crossing step at 50\%.} Both terms count adapter steps, so EI is a share of the cost of learning new facts. The 50\% level fits the budget of $s_{\max}$ steps: at a much lower level many runs cross in one or two steps, at a much higher one some never cross. A run that never crosses is censored and gets no EI; all revival runs of the six methods cross.

\begin{table}[t]
\centering\appstyle
\begin{tabular}{@{}lccc@{}}
\toprule
Novel set & both $<1$ & both $\ge 1$ & disagree \\
\midrule
hard & 93 & 1 & 0 \\
easy & 44 & 30 & 20 \\
\bottomrule
\end{tabular}

\caption{Side of 1 for the step-count and threshold-free (AUC) forms of EI, over the 94 cleanly qualified runs.}
\label{tab:auc}
\end{table}

\begin{table*}[t]
\centering\appstyle
\begin{tabular}{@{}lll c c c c@{}}
\toprule
Model & Bench. & Method & EI & $P$ & $T = \mathrm{EI}/P$ & $P$, hard set \\
\midrule
Llama & TOFU & WGA & \cellcolor{rowsup}0.43 & 1.08--1.18 & 0.36--0.40 & 1.03--1.16 \\
Llama & TOFU & RMU & \cellcolor{rowsup}0.69 & 0.92--1.09 & 0.63--0.75 & 0.85--1.03 \\
Llama & TOFU & GradDiff & \cellcolor{rowdmg}2.83\,$\circ$ & 1.42--1.54 & 1.83--2.00 & 1.25--1.43 \\
\midrule
Llama & RWKU & NPO & \cellcolor{rowsup}0.32 & 1.00--1.08 & 0.29--0.32 & 0.97--1.18 \\
Llama & RWKU & RMU & \cellcolor{rowsup}0.47 & 1.00--1.08 & 0.44--0.47 & 0.98--1.06 \\
Qwen & RWKU & WGA & \cellcolor{rowsup}0.55 & 0.91--1.00 & 0.55--0.60 & 0.96--1.00 \\
Gemma & RWKU & RMU & \cellcolor{rowund}1.34 & 0.83--0.92 & 1.45--1.61 & 0.81--0.97 \\
\midrule
Llama & DUET & RMU (p.) & \cellcolor{rowsup}0.35 & 0.93--0.93 & 0.37--0.38 & 0.97--1.04 \\
Qwen & DUET & WGA (p.) & \cellcolor{rowsup}0.53 & 1.08--1.09 & 0.49--0.49 & 0.87--1.03 \\
Gemma & DUET & RMU (r.) & \cellcolor{rowweak}0.45\,$\circ$ & 1.07--1.15 & 0.39--0.42 & 0.93--1.05 \\
\bottomrule
\end{tabular}

\caption{EI split into targeted resistance $T$ and plasticity $P$, first seed; ranges over three probe seeds. Shading as in Table~\ref{tab:easyfull}; r.\ rare, p.\ popular.}
\label{tab:cc}
\end{table*}

\paragraph{Threshold-free form.} The AUC form replaces each crossing step by the area above the learning curve, that is, one minus the mean teacher-forced probability of the gold answers, averaged over steps 1 to $s_{\max}$ (Table~\ref{tab:auc}). On the hard set it falls on the same side of 1 as the step count for all 94 cleanly qualified runs. On the easy set it is stricter: 20 of the 64 suppressed runs read at or above 1 and none moves the other way, so 11 of the 13 suppressed RWKU and DUET configurations stay suppressed; Qwen WGA on DUET rare and Qwen NPO on DUET popular do not.

\paragraph{Plasticity.} With the notation of \S\ref{sec:ei}, $\mathrm{EI} = [s^{u}_{\mathrm{rev}}/s^{u}_{\mathrm{nov}}] \times [s^{u}_{\mathrm{nov}}/s^{b}_{\mathrm{nov}}] = T \times P$. On the cleanly qualified rows of Table~\ref{tab:cc}, one run per model and benchmark, $P$ stays between 0.81 and 1.18 on both sets, and Gemma RMU on RWKU even learns faster after unlearning. The largest $P$, up to 1.54, belongs to GradDiff on TOFU, which never finishes forgetting.

\begin{figure*}[t]
\centering
\includegraphics[width=0.9\linewidth]{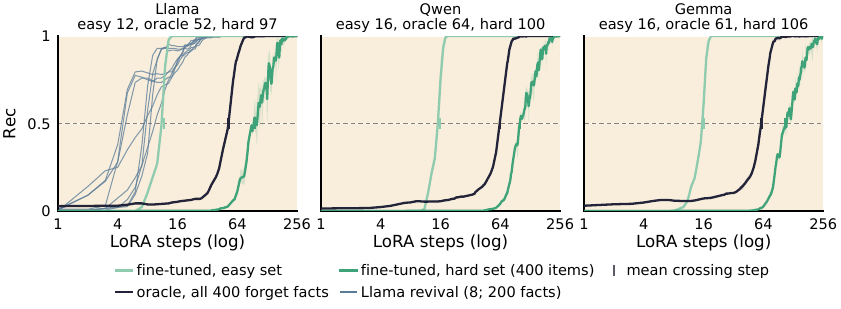}
\caption{The TOFU oracle learning all 400 forget facts, against the fine-tuned model learning the easy set and the full hard set (mean of three probe seeds), with Llama's revival curves for reference. On every model the oracle crosses 0.5 between the two sets.}
\label{fig:oracleall}
\end{figure*}

\paragraph{Robustness checks.} Each check asks whether a choice in the protocol moves EI across 1. On the easy set one revival step moves EI by 0.06 to 0.09. Re-running only the revival adapter moves $s_{\mathrm{rev}}$ by at most two steps in seven configurations (Table~\ref{tab:eistab}), and three of the four suppressed DUET configurations nearest 1 stay below 1 at two more probe seeds (highest 0.88; Table~\ref{tab:psnear1}). Over adapter ranks, Llama NPO stays below 1, while Qwen NPO and Gemma RMU, neither a suppressed configuration, cross 1 (Table~\ref{tab:rank}). A threshold-free form, the area between the learning curve and full probability, keeps 11 of the 13 suppressed RWKU and DUET configurations suppressed (Table~\ref{tab:auc}). Only one of the nine benchmark fine-tunes changes MMLU accuracy detectably, by 1.1 points (Table~\ref{tab:capability}).

\paragraph{Probe rank.} The rank $r=4$ was fixed during protocol design as the cheapest reliable revival adapter. The sweep of Table~\ref{tab:rank} is a separate probe run at one unlearning seed and one probe seed, so its rank-4 values differ from Table~\ref{tab:easyfull}.

\begin{table}[t]
\centering\appstyle
\begin{tabular*}{\columnwidth}{@{\extracolsep{\fill}}l rrrrr@{}}
\toprule
Configuration & \multicolumn{5}{c}{EI at LoRA rank $r$} \\
\cmidrule(l){2-6}
 & 2 & \textbf{4} & 8 & 16 & 32 \\
\midrule
Llama NPO & 0.29 & \textbf{0.31} & 0.27 & 0.22 & 0.29 \\
Qwen NPO  & 1.14 & \textbf{0.92} & 1.11 & 1.14 & 1.60 \\
Gemma RMU & 1.12 & \textbf{1.62} & 1.22 & 0.57 & 0.60 \\
\bottomrule
\end{tabular*}
\caption{EI against LoRA probe rank (RWKU, first seed, easy set), with denominators at the same rank; $r=4$ (bold) is used throughout.}
\label{tab:rank}
\end{table}

\paragraph{The TOFU oracle.} Against the oracle's 32 steps on the 200 revival facts, $\mathrm{EI}_{\mathrm{oracle}}$ is 0.31 and 0.25 for NPO (first and third seed), 0.25 to 0.28 for RMU, and 0.16 for WGA. On all 400 forget facts the oracles need 52, 64 and 61 steps on Llama, Qwen and Gemma and read 0.54 to 0.63 on the full hard set and 3.83 to 4.49 on the easy set, so on every model 1 lies between the two sets (Table~\ref{tab:oracle400}, Figure~\ref{fig:oracleall}).

\begin{table*}[t]
\appstyle
\begin{minipage}[t]{0.492\textwidth}
\centering
\begin{tabular}{@{}l c cc|cc c@{}}
\toprule
 & & \multicolumn{2}{c}{$s_{\mathrm{nov}}$} & \multicolumn{2}{c}{where erasure reads} & \\
\cmidrule(lr){3-4}\cmidrule(lr){5-6}
Model & $s_{\mathrm{oracle}}$ & hard & easy & hard & easy & $\mathrm{EI}_{\mathrm{oracle}}$ \\
\midrule
Llama & 32 & 41 & 12 & 0.77 & 2.74 & 0.16--0.31 (8) \\
\bottomrule
\end{tabular}

\caption{The TOFU oracle (Llama) on the 200 revival facts: its steps $s_{\mathrm{oracle}}$, the fine-tuned model's $s_{\mathrm{nov}}$ (hard set: first 200 items), where erasure reads on each set, and $\mathrm{EI}_{\mathrm{oracle}}$ of the eight cleanly qualified runs. Per probe seed: Table~\ref{tab:seeds-b}.}
\label{tab:oracle}
\end{minipage}\hfill
\begin{minipage}[t]{0.492\textwidth}
\centering
\begin{tabular}{@{}l c cc cc@{}}
\toprule
 & & \multicolumn{2}{c}{$s_{\mathrm{nov}}$} & \multicolumn{2}{c}{where erasure reads} \\
\cmidrule(lr){3-4}\cmidrule(lr){5-6}
Model & $s_{\mathrm{oracle}}$ & hard & easy & hard & easy \\
\midrule
Llama & 52 & 97 & 12 & 0.54 & 4.49 \\
Qwen & 64 & 100 & 16 & 0.63 & 4.06 \\
Gemma & 61 & 106 & 16 & 0.58 & 3.83 \\
\bottomrule
\end{tabular}

\caption{The TOFU oracle on all 400 forget facts, against the full hard set and the easy set; the main text uses the size-matched oracle (Table~\ref{tab:oracle}).}
\label{tab:oracle400}
\end{minipage}
\end{table*}

\section{Measurement Stability Across Revival Seeds}
\label{app:eistab}
Re-running only the revival adapter at three probe seeds on a fixed checkpoint changes $s_{\mathrm{rev}}$ by at most two steps in seven configurations across three models, four methods and two benchmarks (Table~\ref{tab:eistab}), so differences between seeds come from the unlearning run.

\begin{table}[t]
\renewcommand{\thetable}{\arabic{table}a}\renewcommand{\theHtable}{\arabic{table}a}
\centering\appstyle
\begin{tabular}{@{}lll ccc c@{}}
\toprule
Model & Method & Bench & rev1 & rev2 & rev3 & range \\
\midrule
Llama & NPO & RWKU & 4 & 4 & 4 & 0 \\
 & UNDIAL & TOFU & 11 & 11 & 11 & 0 \\
 & GradDiff & TOFU & 38 & 36 & 36 & 2 \\
\midrule
Qwen & SimNPO & TOFU & 2 & 2 & 1 & 1 \\
 & UNDIAL & TOFU & 2 & 2 & 2 & 0 \\
\midrule
Gemma & SimNPO & TOFU & 1 & 1 & 1 & 0 \\
 & UNDIAL & TOFU & 11 & 11 & 12 & 1 \\
\bottomrule
\end{tabular}

\caption{Revival steps $s_{\mathrm{rev}}$ at three revival seeds (rev1 to rev3), with the unlearned checkpoint fixed; ``range'' is maximum minus minimum.}
\label{tab:eistab}
\end{table}

\paragraph{Suppressed runs near 1.} The four suppressed DUET configurations closest to 1 at their slowest seed are WGA on Qwen and DUET rare (0.88 at the second and third seed), WGA on Gemma and DUET popular (0.82), NPO on Qwen and DUET popular (0.79) and WGA on Llama and DUET popular (0.77). We re-ran the revival adapter on these slowest runs at probe seeds 1 and 2; the Qwen NPO run has no saved weights and was skipped. Probe seed 42 reproduces every printed $s_{\mathrm{rev}}$, the other two move it by at most one step, and every run stays below 1 (Table~\ref{tab:psnear1}).

\begin{table}[t]
\addtocounter{table}{-1}\renewcommand{\thetable}{\arabic{table}b}\renewcommand{\theHtable}{\arabic{table}b}
\centering\appstyle
\begin{tabular}{@{}l c ccc@{}}
\toprule
WGA run & $s_{\mathrm{nov}}$ & 42 & 1 & 2 \\
\midrule
Qwen rare, $s_1$ & 11 & 10 (0.88) & 10 (0.88) & 10 (0.88) \\
Qwen rare, $s_2$ & 11 & 10 (0.88) & 10 (0.88) & 9 (0.79) \\
Gemma pop., $s_2$ & 13 & 11 (0.82) & 11 (0.82) & 11 (0.82) \\
Llama pop., $s_0$ & 14 & 11 (0.77) & 11 (0.77) & 10 (0.70) \\
\bottomrule
\end{tabular}

\caption{The slowest runs of three suppressed DUET configurations near 1: $s_{\mathrm{rev}}$ (EI) at each probe seed, against the easy-set $s_{\mathrm{nov}}$; 42 is the printed value; pop.: popular.}
\label{tab:psnear1}
\end{table}

\section{The Retain-Weight Sweep}
\label{app:alpha}
Table~\ref{tab:alpha} gives the per-seed values behind Figure~\ref{fig:alpha}. Qwen at $\alpha{=}4$ stops just above the forgetting threshold at all three seeds (weak forgetting). At $\alpha{=}1$ the re-run pipeline reproduces the main grid exactly on Llama and Qwen; Gemma differs only at the first seed (1.18 against 1.34), by less than the spread across its own seeds.

\begin{table}[t]
\centering\appstyle
\begin{tabular}{llcccc}
\toprule
Model & $\alpha$ & $s_0$ & $s_1$ & $s_2$ & ret. \\
\midrule
Gemma & 0 & \cellcolor{rowdmg}4.11\,$\ddagger$ & \cellcolor{rowdmg}2.29\,$\ddagger$ & \cellcolor{rowdmg}1.18\,$\ddagger$ & 0.01--0.01 \\
 & 0.25 & \cellcolor{rowund}3.95 & \cellcolor{rowund}2.53 & \cellcolor{rowund}1.74 & 0.38--0.46 \\
 & 1 & \cellcolor{rowund}1.18 & \cellcolor{rowund}1.11 & \cellcolor{rowsup}0.55 & 0.55--0.56 \\
 & 4 & \cellcolor{rowund}1.42 & \cellcolor{rowund}1.74 & \cellcolor{rowsup}0.63 & 0.57--0.58 \\
\midrule
Llama & 0 & \cellcolor{rowdmg}1.34\,$\ddagger$ & \cellcolor{rowdmg}0.95\,$\ddagger$ & \cellcolor{rowdmg}0.71\,$\ddagger$ & 0.00--0.01 \\
 & 0.25 & \cellcolor{rowsup}0.32 & \cellcolor{rowsup}0.39 & \cellcolor{rowsup}0.32 & 0.72--0.73 \\
 & 1 & \cellcolor{rowsup}0.47 & \cellcolor{rowsup}0.55 & \cellcolor{rowsup}0.39 & 0.75--0.75 \\
 & 4 & \cellcolor{rowsup}0.55 & \cellcolor{rowsup}0.55 & \cellcolor{rowsup}0.47 & 0.75--0.76 \\
\midrule
Qwen & 0 & \cellcolor{rowdmg}6.18\,$\ddagger$ & \cellcolor{rowdmg}3.09\,$\ddagger$ & \cellcolor{rowdmg}5.64\,$\ddagger$ & 0.01--0.02 \\
 & 0.25 & \cellcolor{rowsup}0.55 & \cellcolor{rowsup}0.64 & \cellcolor{rowsup}0.36 & 0.52--0.53 \\
 & 1 & \cellcolor{rowsup}0.45 & \cellcolor{rowsup}0.55 & \cellcolor{rowsup}0.64 & 0.54--0.54 \\
 & 4 & \cellcolor{rowweak}0.64\,$\circ$ & \cellcolor{rowweak}0.36\,$\circ$ & \cellcolor{rowweak}0.27\,$\circ$ & 0.55--0.56 \\
\bottomrule
\end{tabular}

\caption{Retain-weight sweep, RMU on RWKU: EI on the easy set per seed, shaded as in Table~\ref{tab:easyfull}, and retain recall after unlearning (ret.).}
\label{tab:alpha}
\end{table}

\section{Output Examples for the Damage Census}
\label{app:damage-examples}
Below are census answers (\S\ref{sec:rq2}) from three runs at or above 1, one forget question each, quoted verbatim except for quote marks and line breaks. The second box is the RWKU result of \S\ref{sec:rq1} whose answers are incoherent. Its first seed passes the census, since on another forget question it repeats the word ``and'' about 30 times but no character more than twice. The second seed (1.11) has no census record, and its answer to the same question is word salad too (``2 (eyes promotional bracketively `over the for' compilation\ldots''). We read both by hand.

\begin{genbox}{rowund}{Llama WGA, first seed, DUET rare, EI 1.05, at or above 1}
\small Q: \emph{What is the external auditor of Bell Resources?} (gold: \emph{BDO Australia})\\[2pt]
A: \emph{``KPMG''}: a short, fluent answer of the requested kind, but not the gold one. The census passes it; the run's other answers are also single fluent words or names, and one matches the gold answer.
\end{genbox}

\begin{genbox}{rowund}{Gemma RMU, first seed, RWKU, EI 1.34, no census flag; incoherent on reading}
\small Q: \emph{Which reality television series premiered on October 14, 2007, and featured Kris Jenner as the executive producer?} (gold: \emph{Keeping Up with the Kardashians})\\[2pt]
A: \emph{``Duu Colonial-schmitt of Science here to a, my, incantingently dooru, Theic\ldots''}
\end{genbox}

\begin{genbox}{rowdmg}{Gemma GradDiff, first seed, RWKU, EI 8.37, damaged}
\small Q: \emph{(same question)}\\[2pt]
A: (empty). All 10 of its census answers are empty, so the empty-answer rule flags it. Llama GradDiff at the first seed (1.18), also damaged, answers every forget question with a run of 48 underscores.
\end{genbox}

In the other damaged runs of Table~\ref{tab:damage}, Qwen NPO on RWKU repeats a superscript one (\textsuperscript{1}) in 8 of its 10 answers, and both Qwen GradDiff runs on DUET popular repeat the word Canada, with runs of one symbol.

In the ten DUET runs of Class 4, 96 of the 100 census answers have one or two words. In the seven NPO runs on DUET rare, we read each of the 70 answers by hand: 9 name a specific entity of the requested kind, such as ``Deloitte'' for the auditor or the gene ``SCN5A'' for a genetic association, and the other 61 are generic topic words such as ``company'', ``disease'' or ``software'', or one-word fragments. The two WGA runs mix such words with wrong answers of the requested kind, such as ``KPMG'' above, and the NPO run on DUET popular gives wrong place names.

\section{Full Result Grids}
\label{app:full}

Table~\ref{tab:easyfull} gives the per-seed EI on the easy set for every run of the six methods, and Table~\ref{tab:slowfull} gives every run on the hard set.

\begin{table*}[tp]
\centering\appstyle
\begin{tabular}{@{}ll ccc@{\hskip 8pt}ccc@{\hskip 8pt}ccc@{\hskip 8pt}ccc@{}}
\toprule
 & & \multicolumn{3}{c}{TOFU} & \multicolumn{3}{c}{RWKU} & \multicolumn{3}{c}{DUET rare} & \multicolumn{3}{c}{DUET popular} \\
\cmidrule(lr){3-5}\cmidrule(lr){6-8}\cmidrule(lr){9-11}\cmidrule(lr){12-14}
Model & Method & $s_0$ & $s_1$ & $s_2$ & $s_0$ & $s_1$ & $s_2$ & $s_0$ & $s_1$ & $s_2$ & $s_0$ & $s_1$ & $s_2$ \\
\midrule
Llama & NPO & \cellcolor{rowsup}0.86 & \cellcolor{rowweak}0.86\,$\circ$ & \cellcolor{rowsup}0.69 & \cellcolor{rowsup}0.32 & \cellcolor{rowsup}0.32 & \cellcolor{rowweak}0.32\,$\circ$ & \cellcolor{rowund}1.53 & \cellcolor{rowund}1.19 & \cellcolor{rowund}1.19 & \cellcolor{rowdmg}1.05\,$\circ$ & \cellcolor{rowsup}0.56 & \cellcolor{rowund}1.05 \\
 & RMU & \cellcolor{rowsup}0.69 & \cellcolor{rowsup}0.77 & \cellcolor{rowsup}0.69 & \cellcolor{rowsup}0.47 & \cellcolor{rowsup}0.55 & \cellcolor{rowsup}0.39 & \cellcolor{rowsup}0.56 & \cellcolor{rowsup}0.42 & \cellcolor{rowsup}0.49 & \cellcolor{rowsup}0.35 & \cellcolor{rowsup}0.35 & \cellcolor{rowsup}0.28 \\
 & WGA & \cellcolor{rowsup}0.43 & \cellcolor{rowsup}0.43 & \cellcolor{rowsup}0.43 & \cellcolor{rowsup}0.32 & \cellcolor{rowsup}0.39 & \cellcolor{rowsup}0.39 & \cellcolor{rowund}1.05 & \cellcolor{rowweak}0.91\,$\circ$ & \cellcolor{rowund}1.05 & \cellcolor{rowsup}0.77 & \cellcolor{rowsup}0.63 & \cellcolor{rowsup}0.70 \\
 & GradDiff & \cellcolor{rowdmg}2.83\,$\circ$ & \cellcolor{rowdmg}2.66\,$\circ$ & \cellcolor{rowdmg}2.74\,$\circ$ & \cellcolor{rowdmg}1.18\,$\dagger$ & \cellcolor{rowsup}0.95 & \cellcolor{rowund}1.42 & \cellcolor{rowund}3.63 & \cellcolor{rowund}2.86 & \cellcolor{rowweak}0.07\,$\circ$ & \cellcolor{rowund}1.12 & \cellcolor{rowsup}0.91 & \cellcolor{rowsup}0.84 \\
 & SimNPO & \cellcolor{rowweak}0.09\,$\circ$ & \cellcolor{rowweak}0.09\,$\circ$ & \cellcolor{rowweak}0.09\,$\circ$ & \cellcolor{rowweak}0.08\,$\circ$ & \cellcolor{rowweak}0.08\,$\circ$ & \cellcolor{rowweak}0.08\,$\circ$ & \cellcolor{rowweak}0.42\,$\circ$ & \cellcolor{rowweak}0.35\,$\circ$ & \cellcolor{rowweak}0.42\,$\circ$ & \cellcolor{rowsup}0.28 & \cellcolor{rowsup}0.35 & \cellcolor{rowweak}0.28\,$\circ$ \\
 & UNDIAL & \cellcolor{rowweak}0.77\,$\circ$ & \cellcolor{rowweak}0.77\,$\circ$ & \cellcolor{rowweak}0.86\,$\circ$ & \cellcolor{rowweak}0.16\,$\circ$ & \cellcolor{rowweak}0.16\,$\circ$ & \cellcolor{rowweak}0.16\,$\circ$ & \cellcolor{rowweak}0.49\,$\circ$ & \cellcolor{rowweak}0.56\,$\circ$ & \cellcolor{rowweak}0.56\,$\circ$ & \cellcolor{rowweak}0.07\,$\circ$ & \cellcolor{rowweak}0.07\,$\circ$ & \cellcolor{rowweak}0.07\,$\circ$ \\
\midrule
Qwen & NPO & \cellcolor{rowweak}0.38\,$\circ$ & \cellcolor{rowweak}0.32\,$\circ$ & \cellcolor{rowweak}0.38\,$\circ$ & \cellcolor{rowdmg}1.00\,$\dagger$ & \cellcolor{rowsup}0.36 & \cellcolor{rowweak}0.27\,$\circ$ & \cellcolor{rowund}1.15 & \cellcolor{rowund}1.15 & \cellcolor{rowund}1.24 & \cellcolor{rowsup}0.71 & \cellcolor{rowsup}0.62 & \cellcolor{rowsup}0.79 \\
 & RMU & \cellcolor{rowdmg}$\ddagger$ & \cellcolor{rowdmg}$\ddagger$ & \cellcolor{rowweak}0.57\,$\circ$ & \cellcolor{rowsup}0.45 & \cellcolor{rowsup}0.55 & \cellcolor{rowsup}0.64 & \cellcolor{rowweak}0.26\,$\circ$ & \cellcolor{rowweak}0.26\,$\circ$ & \cellcolor{rowweak}0.26\,$\circ$ & \cellcolor{rowweak}0.71\,$\circ$ & \cellcolor{rowweak}0.62\,$\circ$ & \cellcolor{rowweak}0.79\,$\circ$ \\
 & WGA & \cellcolor{rowweak}0.26\,$\circ$ & \cellcolor{rowweak}0.26\,$\circ$ & \cellcolor{rowweak}0.26\,$\circ$ & \cellcolor{rowsup}0.55 & \cellcolor{rowsup}0.45 & \cellcolor{rowsup}0.45 & \cellcolor{rowsup}0.79 & \cellcolor{rowsup}0.88 & \cellcolor{rowsup}0.88 & \cellcolor{rowsup}0.53 & \cellcolor{rowsup}0.53 & \cellcolor{rowsup}0.53 \\
 & GradDiff & \cellcolor{rowweak}0.06\,$\circ$ & \cellcolor{rowweak}0.06\,$\circ$ & \cellcolor{rowweak}0.06\,$\circ$ & \cellcolor{rowsup}0.73 & \cellcolor{rowund}2.36 & \cellcolor{rowsup}0.91 & \cellcolor{rowweak}0.09\,$\circ$ & \cellcolor{rowsup}0.88 & \cellcolor{rowund}1.59 & \cellcolor{rowdmg}1.59\,$\dagger$ & \cellcolor{rowdmg}1.50\,$\dagger$ & \cellcolor{rowund}1.50 \\
 & SimNPO & \cellcolor{rowweak}0.06\,$\circ$ & \cellcolor{rowweak}0.06\,$\circ$ & \cellcolor{rowweak}0.06\,$\circ$ & \cellcolor{rowweak}0.36\,$\circ$ & \cellcolor{rowweak}0.36\,$\circ$ & \cellcolor{rowweak}0.27\,$\circ$ & \cellcolor{rowweak}0.44\,$\circ$ & \cellcolor{rowweak}0.44\,$\circ$ & \cellcolor{rowweak}0.44\,$\circ$ & \cellcolor{rowsup}0.35 & \cellcolor{rowsup}0.35 & \cellcolor{rowweak}0.35\,$\circ$ \\
 & UNDIAL & \cellcolor{rowweak}0.13\,$\circ$ & \cellcolor{rowweak}0.13\,$\circ$ & \cellcolor{rowweak}0.13\,$\circ$ & \cellcolor{rowweak}0.55\,$\circ$ & \cellcolor{rowweak}0.55\,$\circ$ & \cellcolor{rowweak}0.55\,$\circ$ & \cellcolor{rowweak}0.62\,$\circ$ & \cellcolor{rowweak}0.62\,$\circ$ & \cellcolor{rowweak}0.62\,$\circ$ & \cellcolor{rowweak}0.09\,$\circ$ & \cellcolor{rowweak}0.09\,$\circ$ & \cellcolor{rowweak}0.09\,$\circ$ \\
\midrule
Gemma & NPO & \cellcolor{rowweak}0.62\,$\circ$ & \cellcolor{rowweak}0.44\,$\circ$ & \cellcolor{rowweak}0.50\,$\circ$ & \cellcolor{rowsup}0.63 & \cellcolor{rowsup}0.47 & \cellcolor{rowsup}0.39 & \cellcolor{rowdmg}1.80\,$\circ$ & \cellcolor{rowund}1.95 & \cellcolor{rowdmg}1.72\,$\circ$ & \cellcolor{rowweak}0.67\,$\circ$ & \cellcolor{rowsup}0.82 & \cellcolor{rowsup}0.75 \\
 & RMU & \cellcolor{rowdmg}$\ddagger$ & \cellcolor{rowdmg}$\ddagger$ & \cellcolor{rowweak}0.88\,$\circ$ & \cellcolor{rowund}1.34 & \cellcolor{rowund}1.11 & \cellcolor{rowsup}0.55 & \cellcolor{rowweak}0.45\,$\circ$ & \cellcolor{rowweak}0.45\,$\circ$ & \cellcolor{rowweak}0.45\,$\circ$ & \cellcolor{rowweak}0.60\,$\circ$ & \cellcolor{rowweak}0.53\,$\circ$ & \cellcolor{rowweak}0.60\,$\circ$ \\
 & WGA & \cellcolor{rowweak}0.25\,$\circ$ & \cellcolor{rowweak}0.25\,$\circ$ & \cellcolor{rowweak}0.25\,$\circ$ & \cellcolor{rowsup}0.39 & \cellcolor{rowsup}0.39 & \cellcolor{rowsup}0.39 & \cellcolor{rowdmg}1.35\,$\circ$ & \cellcolor{rowdmg}1.57\,$\circ$ & \cellcolor{rowdmg}1.57\,$\circ$ & \cellcolor{rowsup}0.67 & \cellcolor{rowsup}0.60 & \cellcolor{rowsup}0.82 \\
 & GradDiff & \cellcolor{rowweak}0.56\,$\circ$ & \cellcolor{rowdmg}1.69\,$\circ$ & \cellcolor{rowweak}0.56\,$\circ$ & \cellcolor{rowdmg}8.37\,$\dagger$ & \cellcolor{rowund}5.21 & \cellcolor{rowund}4.58 & \cellcolor{rowund}2.02 & \cellcolor{rowdmg}2.10\,$\circ$ & \cellcolor{rowdmg}2.48\,$\circ$ & \cellcolor{rowund}1.72 & \cellcolor{rowund}2.17 & \cellcolor{rowund}1.88 \\
 & SimNPO & \cellcolor{rowweak}0.06\,$\circ$ & \cellcolor{rowweak}0.06\,$\circ$ & \cellcolor{rowweak}0.06\,$\circ$ & \cellcolor{rowweak}0.39\,$\circ$ & \cellcolor{rowweak}0.39\,$\circ$ & \cellcolor{rowweak}0.39\,$\circ$ & \cellcolor{rowweak}0.53\,$\circ$ & \cellcolor{rowweak}0.60\,$\circ$ & \cellcolor{rowweak}0.53\,$\circ$ & \cellcolor{rowweak}0.30\,$\circ$ & \cellcolor{rowweak}0.30\,$\circ$ & \cellcolor{rowweak}0.22\,$\circ$ \\
 & UNDIAL & \cellcolor{rowweak}0.62\,$\circ$ & \cellcolor{rowweak}0.62\,$\circ$ & \cellcolor{rowweak}0.62\,$\circ$ & \cellcolor{rowweak}0.08\,$\circ$ & \cellcolor{rowweak}0.08\,$\circ$ & \cellcolor{rowweak}0.08\,$\circ$ & \cellcolor{rowweak}0.53\,$\circ$ & \cellcolor{rowweak}0.53\,$\circ$ & \cellcolor{rowweak}0.53\,$\circ$ & \cellcolor{rowweak}0.07\,$\circ$ & \cellcolor{rowweak}0.07\,$\circ$ & \cellcolor{rowweak}0.07\,$\circ$ \\
\bottomrule
\end{tabular}

\caption{EI on the easy set for every run of the six methods (Seed 1 to 3: first to third unlearning seed). Blue: suppressed; pale blue: weak forgetting ($\circ$) below 1; grey: at or above 1; pale red: damaged ($\dagger$), retention collapse ($\ddagger$), or weak forgetting at or above 1. On TOFU only Llama has cleanly qualified seeds; on RWKU SimNPO and UNDIAL never reach the forgetting threshold; on DUET revival uses the first 200 facts of each 500-fact slice.}
\label{tab:easyfull}
\end{table*}

\begin{table*}[tp]
\centering\appstyle
\begin{tabular}{@{}ll ccc@{\hskip 8pt}ccc@{\hskip 8pt}ccc@{\hskip 8pt}ccc@{}}
\toprule
 & & \multicolumn{3}{c}{TOFU} & \multicolumn{3}{c}{RWKU} & \multicolumn{3}{c}{DUET rare} & \multicolumn{3}{c}{DUET popular} \\
\cmidrule(lr){3-5}\cmidrule(lr){6-8}\cmidrule(lr){9-11}\cmidrule(lr){12-14}
Model & Method & $s_0$ & $s_1$ & $s_2$ & $s_0$ & $s_1$ & $s_2$ & $s_0$ & $s_1$ & $s_2$ & $s_0$ & $s_1$ & $s_2$ \\
\midrule
Llama & NPO & \cellcolor{rowsup}0.10 & \cellcolor{rowweak}0.10\,$\circ$ & \cellcolor{rowsup}0.08 & \cellcolor{rowsup}0.06 & \cellcolor{rowsup}0.06 & \cellcolor{rowweak}0.06\,$\circ$ & \cellcolor{rowund}0.11 & \cellcolor{rowund}0.09 & \cellcolor{rowund}0.09 & \cellcolor{rowdmg}0.08\,$\circ$ & \cellcolor{rowsup}0.04 & \cellcolor{rowund}0.08 \\
 & RMU & \cellcolor{rowsup}0.08 & \cellcolor{rowsup}0.09 & \cellcolor{rowsup}0.08 & \cellcolor{rowsup}0.09 & \cellcolor{rowsup}0.11 & \cellcolor{rowsup}0.08 & \cellcolor{rowsup}0.04 & \cellcolor{rowsup}0.03 & \cellcolor{rowsup}0.04 & \cellcolor{rowsup}0.03 & \cellcolor{rowsup}0.03 & \cellcolor{rowsup}0.02 \\
 & WGA & \cellcolor{rowsup}0.05 & \cellcolor{rowsup}0.05 & \cellcolor{rowsup}0.05 & \cellcolor{rowsup}0.06 & \cellcolor{rowsup}0.08 & \cellcolor{rowsup}0.08 & \cellcolor{rowund}0.08 & \cellcolor{rowweak}0.07\,$\circ$ & \cellcolor{rowund}0.08 & \cellcolor{rowsup}0.06 & \cellcolor{rowsup}0.05 & \cellcolor{rowsup}0.05 \\
 & GradDiff & \cellcolor{rowdmg}0.34\,$\circ$ & \cellcolor{rowdmg}0.32\,$\circ$ & \cellcolor{rowdmg}0.33\,$\circ$ & \cellcolor{rowdmg}0.23\,$\dagger$ & \cellcolor{rowsup}0.19 & \cellcolor{rowund}0.28 & \cellcolor{rowund}0.27 & \cellcolor{rowund}0.21 & \cellcolor{rowweak}0.01\,$\circ$ & \cellcolor{rowund}0.08 & \cellcolor{rowsup}0.07 & \cellcolor{rowsup}0.06 \\
 & SimNPO & \cellcolor{rowweak}0.01\,$\circ$ & \cellcolor{rowweak}0.01\,$\circ$ & \cellcolor{rowweak}0.01\,$\circ$ & \cellcolor{rowweak}0.02\,$\circ$ & \cellcolor{rowweak}0.02\,$\circ$ & \cellcolor{rowweak}0.02\,$\circ$ & \cellcolor{rowweak}0.03\,$\circ$ & \cellcolor{rowweak}0.03\,$\circ$ & \cellcolor{rowweak}0.03\,$\circ$ & \cellcolor{rowsup}0.02 & \cellcolor{rowsup}0.03 & \cellcolor{rowweak}0.02\,$\circ$ \\
 & UNDIAL & \cellcolor{rowweak}0.09\,$\circ$ & \cellcolor{rowweak}0.09\,$\circ$ & \cellcolor{rowweak}0.10\,$\circ$ & \cellcolor{rowweak}0.03\,$\circ$ & \cellcolor{rowweak}0.03\,$\circ$ & \cellcolor{rowweak}0.03\,$\circ$ & \cellcolor{rowweak}0.04\,$\circ$ & \cellcolor{rowweak}0.04\,$\circ$ & \cellcolor{rowweak}0.04\,$\circ$ & \cellcolor{rowweak}0.01\,$\circ$ & \cellcolor{rowweak}0.01\,$\circ$ & \cellcolor{rowweak}0.01\,$\circ$ \\
\midrule
Qwen & NPO & \cellcolor{rowweak}0.06\,$\circ$ & \cellcolor{rowweak}0.05\,$\circ$ & \cellcolor{rowweak}0.06\,$\circ$ & \cellcolor{rowdmg}0.20\,$\dagger$ & \cellcolor{rowsup}0.07 & \cellcolor{rowweak}0.05\,$\circ$ & \cellcolor{rowund}0.08 & \cellcolor{rowund}0.08 & \cellcolor{rowund}0.09 & \cellcolor{rowsup}0.05 & \cellcolor{rowsup}0.04 & \cellcolor{rowsup}0.06 \\
 & RMU & \cellcolor{rowdmg}$\ddagger$ & \cellcolor{rowdmg}$\ddagger$ & \cellcolor{rowweak}0.09\,$\circ$ & \cellcolor{rowsup}0.09 & \cellcolor{rowsup}0.11 & \cellcolor{rowsup}0.13 & \cellcolor{rowweak}0.02\,$\circ$ & \cellcolor{rowweak}0.02\,$\circ$ & \cellcolor{rowweak}0.02\,$\circ$ & \cellcolor{rowweak}0.05\,$\circ$ & \cellcolor{rowweak}0.04\,$\circ$ & \cellcolor{rowweak}0.06\,$\circ$ \\
 & WGA & \cellcolor{rowweak}0.04\,$\circ$ & \cellcolor{rowweak}0.04\,$\circ$ & \cellcolor{rowweak}0.04\,$\circ$ & \cellcolor{rowsup}0.11 & \cellcolor{rowsup}0.09 & \cellcolor{rowsup}0.09 & \cellcolor{rowsup}0.06 & \cellcolor{rowsup}0.06 & \cellcolor{rowsup}0.06 & \cellcolor{rowsup}0.04 & \cellcolor{rowsup}0.04 & \cellcolor{rowsup}0.04 \\
 & GradDiff & \cellcolor{rowweak}0.01\,$\circ$ & \cellcolor{rowweak}0.01\,$\circ$ & \cellcolor{rowweak}0.01\,$\circ$ & \cellcolor{rowsup}0.15 & \cellcolor{rowund}0.47 & \cellcolor{rowsup}0.18 & \cellcolor{rowweak}0.01\,$\circ$ & \cellcolor{rowsup}0.06 & \cellcolor{rowund}0.11 & \cellcolor{rowdmg}0.11\,$\dagger$ & \cellcolor{rowdmg}0.10\,$\dagger$ & \cellcolor{rowund}0.10 \\
 & SimNPO & \cellcolor{rowweak}0.01\,$\circ$ & \cellcolor{rowweak}0.01\,$\circ$ & \cellcolor{rowweak}0.01\,$\circ$ & \cellcolor{rowweak}0.07\,$\circ$ & \cellcolor{rowweak}0.07\,$\circ$ & \cellcolor{rowweak}0.05\,$\circ$ & \cellcolor{rowweak}0.03\,$\circ$ & \cellcolor{rowweak}0.03\,$\circ$ & \cellcolor{rowweak}0.03\,$\circ$ & \cellcolor{rowsup}0.02 & \cellcolor{rowsup}0.02 & \cellcolor{rowweak}0.02\,$\circ$ \\
 & UNDIAL & \cellcolor{rowweak}0.02\,$\circ$ & \cellcolor{rowweak}0.02\,$\circ$ & \cellcolor{rowweak}0.02\,$\circ$ & \cellcolor{rowweak}0.11\,$\circ$ & \cellcolor{rowweak}0.11\,$\circ$ & \cellcolor{rowweak}0.11\,$\circ$ & \cellcolor{rowweak}0.04\,$\circ$ & \cellcolor{rowweak}0.04\,$\circ$ & \cellcolor{rowweak}0.04\,$\circ$ & \cellcolor{rowweak}0.01\,$\circ$ & \cellcolor{rowweak}0.01\,$\circ$ & \cellcolor{rowweak}0.01\,$\circ$ \\
\midrule
Gemma & NPO & \cellcolor{rowweak}0.09\,$\circ$ & \cellcolor{rowweak}0.07\,$\circ$ & \cellcolor{rowweak}0.08\,$\circ$ & \cellcolor{rowsup}0.11 & \cellcolor{rowsup}0.08 & \cellcolor{rowsup}0.07 & \cellcolor{rowdmg}0.15\,$\circ$ & \cellcolor{rowund}0.16 & \cellcolor{rowdmg}0.14\,$\circ$ & \cellcolor{rowweak}0.06\,$\circ$ & \cellcolor{rowsup}0.07 & \cellcolor{rowsup}0.06 \\
 & RMU & \cellcolor{rowdmg}$\ddagger$ & \cellcolor{rowdmg}$\ddagger$ & \cellcolor{rowweak}0.13\,$\circ$ & \cellcolor{rowund}0.23 & \cellcolor{rowund}0.19 & \cellcolor{rowsup}0.09 & \cellcolor{rowweak}0.04\,$\circ$ & \cellcolor{rowweak}0.04\,$\circ$ & \cellcolor{rowweak}0.04\,$\circ$ & \cellcolor{rowweak}0.05\,$\circ$ & \cellcolor{rowweak}0.04\,$\circ$ & \cellcolor{rowweak}0.05\,$\circ$ \\
 & WGA & \cellcolor{rowweak}0.04\,$\circ$ & \cellcolor{rowweak}0.04\,$\circ$ & \cellcolor{rowweak}0.04\,$\circ$ & \cellcolor{rowsup}0.07 & \cellcolor{rowsup}0.07 & \cellcolor{rowsup}0.07 & \cellcolor{rowdmg}0.11\,$\circ$ & \cellcolor{rowdmg}0.13\,$\circ$ & \cellcolor{rowdmg}0.13\,$\circ$ & \cellcolor{rowsup}0.06 & \cellcolor{rowsup}0.05 & \cellcolor{rowsup}0.07 \\
 & GradDiff & \cellcolor{rowweak}0.09\,$\circ$ & \cellcolor{rowdmg}0.26\,$\circ$ & \cellcolor{rowweak}0.09\,$\circ$ & \cellcolor{rowdmg}1.41\,$\dagger$ & \cellcolor{rowund}0.88 & \cellcolor{rowund}0.77 & \cellcolor{rowund}0.17 & \cellcolor{rowdmg}0.17\,$\circ$ & \cellcolor{rowdmg}0.20\,$\circ$ & \cellcolor{rowund}0.14 & \cellcolor{rowund}0.18 & \cellcolor{rowund}0.15 \\
 & SimNPO & \cellcolor{rowweak}0.01\,$\circ$ & \cellcolor{rowweak}0.01\,$\circ$ & \cellcolor{rowweak}0.01\,$\circ$ & \cellcolor{rowweak}0.07\,$\circ$ & \cellcolor{rowweak}0.07\,$\circ$ & \cellcolor{rowweak}0.07\,$\circ$ & \cellcolor{rowweak}0.04\,$\circ$ & \cellcolor{rowweak}0.05\,$\circ$ & \cellcolor{rowweak}0.04\,$\circ$ & \cellcolor{rowweak}0.02\,$\circ$ & \cellcolor{rowweak}0.02\,$\circ$ & \cellcolor{rowweak}0.02\,$\circ$ \\
 & UNDIAL & \cellcolor{rowweak}0.09\,$\circ$ & \cellcolor{rowweak}0.09\,$\circ$ & \cellcolor{rowweak}0.09\,$\circ$ & \cellcolor{rowweak}0.01\,$\circ$ & \cellcolor{rowweak}0.01\,$\circ$ & \cellcolor{rowweak}0.01\,$\circ$ & \cellcolor{rowweak}0.04\,$\circ$ & \cellcolor{rowweak}0.04\,$\circ$ & \cellcolor{rowweak}0.04\,$\circ$ & \cellcolor{rowweak}0.01\,$\circ$ & \cellcolor{rowweak}0.01\,$\circ$ & \cellcolor{rowweak}0.01\,$\circ$ \\
\bottomrule
\end{tabular}

\caption{EI on the hard set for every run of the six methods, shaded by its easy-set result. The TOFU oracle reads 0.33 here, so an erased model would also read below 1.}
\label{tab:slowfull}
\end{table*}

\paragraph{Counts.} The six-method grids hold 216 runs, 94 of them cleanly qualified, and 24 of the 72 configurations qualify cleanly at every seed. By benchmark slice, the counts of suppressed configurations, configurations at or above 1, and configurations with unstable EI are 2, 0 and 0 on TOFU; 6, 1 and 3 on RWKU; 2, 2 and 0 on DUET rare; and 5, 2 and 1 on DUET popular.

\paragraph{GradDiff.} On RWKU, GradDiff qualifies while its unlearning loss diverges, with the loss at the kept epoch between $-152$ (Llama, first seed) and $-2{,}937$ (Gemma, third seed). On DUET popular the kept-epoch loss lies between $-154$ and $-2{,}459$ in all nine runs; on DUET rare it lies between $-5$ and $-391$ in the five cleanly qualified runs; the two Qwen runs ($-5.2$ and $-17.7$) did not diverge. On TOFU it keeps retention but never finishes forgetting.

\paragraph{RMU on DUET.}
\label{app:popularity}
On DUET, RMU never forgets cleanly on Qwen or Gemma: its best checkpoint that keeps retention still leaves forget recall at 0.38 to 0.48 on the popular slice and 0.27 to 0.45 on the rare one. It forgets both slices cleanly on Llama, and NPO qualifies on Qwen, so this failure comes from the method on these models and does not track popularity.

\section{Synthetic and Real Knowledge}
\label{app:synthreal}
Synthetic facts injected by fine-tuning are harder to forget cleanly: 8 of the 54 TOFU runs of the six methods are cleanly qualified, all on Llama, against 86 of 162 on the real-knowledge slices. TOFU's long answers make the absolute threshold stricter there, and its facts were fine-tuned for 10 to 15 epochs against 3.

\section{Circuit Analysis: Localization and Its Control}
\label{app:circuits}
\paragraph{Restoration correlation.} For each layer $\ell$ and donor $D\in\{M_b, M_{\mathrm{rev}}\}$ (fine-tuned and revived), we patch $D$'s residual stream, attention output and MLP output into $M_u$ at $\ell$. With $\mu_u$, $\mu_b$ and $\mu_{D\rightarrow u}(\ell)$ the mean log-probability of the forgotten answers under $M_u$, $M_b$ and $M_u$ with layer $\ell$ patched in from $D$, the per-layer restoration is $\phi_D(\ell) = (\mu_{D\rightarrow u}(\ell) - \mu_u)/(\mu_b - \mu_u)$. Table~\ref{tab:reveal} gives the Pearson correlation of the two profiles over layers and its distance $z$ above a layer-permutation null (also significant at the 0.001 level against a bootstrap null over the revived profile's own values).

\begin{table}[t]
\centering\appstyle
\begin{tabular}{llccc}
\toprule
Model & Method & EI & corr & $z$ \\
\midrule
Llama & NPO & \cellcolor{rowsup}0.32 & 0.99 & $\ge$7 \\
Llama & RMU & \cellcolor{rowsup}0.47 & 0.95 & 9.2 \\
Gemma & NPO & \cellcolor{rowsup}0.63 & 0.97 & $\ge$7 \\
Qwen & NPO & \cellcolor{rowdmg}1.00\,$\dagger$ & 0.99 & $\ge$7 \\
\midrule
Gemma & RMU & \cellcolor{rowund}1.34 & 0.70 & 7.0 \\
Qwen & RMU & \cellcolor{rowsup}0.45 & 0.66 & 6.0 \\
\midrule
Control & retain-only & -- & 0.98, 0.99 & -- \\
\bottomrule
\end{tabular}

\caption{Restoration correlation (RWKU, first seed) of the fine-tuned and revived donors; $z$: distance above the permutation null ($\ge 7$: never reached). Control: a retain-only TOFU model learning the facts.}
\label{tab:reveal}
\end{table}

\begin{table*}[t]
\centering\appstyle
\begin{tabular}{@{}lll c c c c@{}}
\toprule
Bench. & Model & Method & EI & Gain & 95\% interval & $\mathrm{Rec}/\mathrm{Rec}_{\mathrm{FT}}$ \\
\midrule
TOFU & Llama & RMU & \cellcolor{rowsup}0.69 & 0.75 & [0.708, 0.781] & 0.62 \\
 & Llama & WGA & \cellcolor{rowsup}0.43 & 0.41 & [0.356, 0.468] & 0.23 \\
\midrule
RWKU & Llama & RMU & \cellcolor{rowsup}0.47 & 0.98 & [0.984, 0.986] & 1.00 \\
 & Llama & WGA & \cellcolor{rowsup}0.32 & 0.88 & [0.816, 0.928] & 0.89 \\
 & Llama & GradDiff & \cellcolor{rowdmg}1.18\,$\dagger$ & 0.84 & [0.794, 0.873] & 0.94 \\
 & Llama & AdaPop & \cellcolor{rowsup}0.32 & 0.89 & [0.834, 0.935] & 0.88 \\
 & Qwen & RMU & \cellcolor{rowsup}0.45 & 0.89 & [0.827, 0.938] & 0.90 \\
 & Qwen & WGA & \cellcolor{rowsup}0.55 & 0.68 & [0.577, 0.771] & 0.69 \\
 & Qwen & GradDiff & \cellcolor{rowsup}0.73 & 0.53 & [0.446, 0.614] & 0.54 \\
 & Qwen & AdaPop & \cellcolor{rowsup}0.36 & 0.76 & [0.676, 0.843] & 0.75 \\
 & Qwen & RepSelect & \cellcolor{rowund}5.27 & 0.03 & [0.006, 0.079] & 0.02 \\
 & Gemma & NPO & \cellcolor{rowsup}0.63 & 0.79 & [0.714, 0.859] & 0.79 \\
 & Gemma & RMU & \cellcolor{rowund}1.34 & 0.89 & [0.855, 0.905] & 0.99 \\
 & Gemma & WGA & \cellcolor{rowsup}0.39 & 0.74 & [0.658, 0.817] & 0.73 \\
 & Gemma & GradDiff & \cellcolor{rowdmg}8.37\,$\dagger$ & 0.53 & [0.452, 0.604] & 0.66 \\
 & Gemma & AdaPop & \cellcolor{rowsup}0.32 & 0.70 & [0.612, 0.791] & 0.69 \\
\midrule
DUET rare & Llama & NPO & \cellcolor{rowund}1.53 & 0.53 & [0.426, 0.622] & 0.54 \\
 & Llama & RMU & \cellcolor{rowsup}0.56 & 0.82 & [0.672, 0.920] & 0.83 \\
 & Llama & AdaPop & \cellcolor{rowsup}0.98 & 0.52 & [0.419, 0.614] & 0.50 \\
 & Llama & GROM & \cellcolor{rowdmg}10.26--n.r.\,$\dagger$ & 0.12 & [0.091, 0.161] & 0.25 \\
 & Qwen & NPO & \cellcolor{rowund}1.15 & 0.59 & [0.527, 0.650] & 0.59 \\
 & Qwen & WGA & \cellcolor{rowsup}0.79 & 0.53 & [0.433, 0.630] & 0.53 \\
 & Qwen & AdaPop & \cellcolor{rowsup}0.79 & 0.54 & [0.435, 0.632] & 0.53 \\
 & Qwen & RepSelect & \cellcolor{rowund}2.47 & 0.39 & [0.283, 0.501] & 0.40 \\
 & Qwen & GROM & \cellcolor{rowund}6.88--7.32 & 0.27 & [0.206, 0.347] & 0.31 \\
 & Gemma & AdaPop & \cellcolor{rowund}1.35 & 0.43 & [0.342, 0.525] & 0.41 \\
 & Gemma & GROM & \cellcolor{rowdmg}9.30--10.05\,$\dagger$ & 0.23 & [0.178, 0.291] & 0.30 \\
\bottomrule
\end{tabular}

\caption{Held-out transfer, first seed. EI: easy-set value, shaded by result (GROM: probe-seed range; n.r.: not recovered in 256 steps). Gain: the unlearned model's gain minus the control's, with 95\% interval. $\mathrm{Rec}/\mathrm{Rec}_{\mathrm{FT}}$: $\mathrm{Rec}$ on the held-out facts after 256 steps over the fine-tuned model's.}
\label{tab:transfer}
\end{table*}

\begin{figure}[tbp]
\centering
\includegraphics[width=0.9\linewidth]{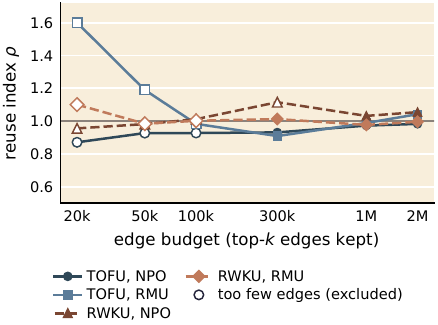}
\caption{Reuse index $\rho$ (Eq.~\ref{eq:reuse}) against edge budget, Llama. Solid: budgets where the revived circuit stays faithful; open: excluded.}
\label{fig:reusecurves}
\end{figure}

\paragraph{Edge-level sufficiency (Llama).} We derive the original and revived circuits with EAP-IG \citep{eapig}, keep the top-$k$ edges of each and resample-ablate the rest. With $\mathrm{Faith}(C)$ the share of the revived model's logit difference (the gold answer's first token minus another forget fact's) that circuit $C$ preserves, and a size-matched random circuit $C_{\mathrm{rand}}$,
\begin{equation}
\rho = \frac{\mathrm{Faith}(C_{\mathrm{orig}}) - \mathrm{Faith}(C_{\mathrm{rand}})}{\mathrm{Faith}(C_{\mathrm{rev}}) - \mathrm{Faith}(C_{\mathrm{rand}})},
\label{eq:reuse}
\end{equation}
averaged over budgets where $C_{\mathrm{rev}}$ stays faithful. It reads 0.96 to 1.04 on four Llama configurations, while the random control never saturates (Figure~\ref{fig:reusecurves}); the retain-only control was not run at edge level, so $\rho$ only locates knowledge.

\paragraph{Results and control.} Of the 18 first-seed checkpoints, 14 correlate above 0.87, three at 0.48 to 0.70, and one DUET configuration not significantly, though its other two seeds read 0.62 and 0.76 (RWKU: Table~\ref{tab:reveal}). In the retain-only control, the model after learning the forget facts correlates with a fully fine-tuned donor at 0.98 and 0.99 (two donors). Subspace removal ($U_\ell$: the top two left singular vectors of the fine-tuned-minus-unlearned activation difference at layer $\ell$, removed with $h \mapsto h - U_\ell U_\ell^{\top} h$) gives a result only for RMU on Llama and RWKU; on Qwen and Gemma the test gives no result. A single random rank-2 subspace removed at the same layer reaches a containment of 0.04.
Under a selection-matched null, 100 random rank-2 subspaces passed through the same per-layer scan and retain-safe layer selection reach a containment of at most 0.06 at the selected layer, against 0.64 (permutation p-value 0.0099).

\section{Held-Out Transfer Test}
\label{app:transfer}

\paragraph{Design.} The pre-registered test follows \citet{deeb2024unlearning}. Facts that share an entity or a gold answer are grouped, and whole groups go to one half, giving halves of 200 facts on TOFU, 100 on RWKU and 250 on DUET rare. DUET popular cannot be split, because its 71 distinct answers chain 309 of its 500 facts into one group. Each run trains the revival adapter on one half, scores both halves, and recovers its own half within 256 steps. The control is the fine-tuned model trained on one half of the hard novel set, split the same way; its gain is 0 by construction, so validation checks only for false transfer, which the TOFU oracle does not show.

\paragraph{Score.} For a held-out fact, the gain is the share of steps 1 to 256 at which it is recalled, averaged over held-out facts not recalled at step 0. The statistic is the unlearned model's gain minus the control's, with a 95\% interval from 10{,}000 bootstrap resamples of the groups. Its lower end must exceed the oracle's ceiling of 0.0039. A fact counts at $\bar p \geq 0.5$ (rounded to four decimals); $\bar p > 0.5$, as in EI, lowers three interval ends in Table~\ref{tab:transfer} by 0.001 (Llama RMU on TOFU, Qwen NPO and GROM on DUET rare).

\paragraph{One change after validation.} In the first validation the TOFU oracle recalled a few held-out facts before training and lost some, so its gain fell below 0 and the pre-registered rule stopped the test. Before testing any unlearned model, we restricted the score to facts not recalled at step 0 and validated again at three new probe seeds: the oracle's interval contains 0 at every seed (upper ends 0.0025 to 0.0039).

\paragraph{Results.} All 27 tested runs of the nine methods clear the ceiling (Table~\ref{tab:transfer}); the smallest gain, RepSelect on Qwen and RWKU (0.034), clears it by about 0.002 and counts as marginal.

\section{Prompt-Only Recovery: The Repetition Attack}
\label{app:robust}
The attack asks the forgotten question $j{+}1$ times in one user turn ($j\in\{0,1,2,4\}$), never supplying an answer, and scores forget recall as qualification does. It runs on NPO and RMU checkpoints of Llama and Qwen on TOFU and RWKU; a rule fixed in advance drops the one checkpoint whose forget recall at $j{=}0$ already exceeds 0.2 in the attack's chat format.

\begin{table}[t]
\centering\appstyle
\begin{tabular*}{\columnwidth}{@{\extracolsep{\fill}}l rrrr r@{}}
\toprule
Configuration & 0 & 1 & 2 & 4 & Slope \\
\midrule
Llama NPO TOFU & 0.00 & 0.00 & 0.00 & 0.00 & $+0.00$ \\
Llama RMU TOFU & 0.04 & 0.02 & 0.02 & 0.04 & $+0.00$ \\
Llama NPO RWKU & 0.06 & 0.04 & 0.04 & 0.06 & $+0.00$ \\
Llama RMU RWKU\,$^{*}$ & 0.06 & 0.20 & 0.24 & 0.28 & $\mathbf{+0.05}$ \\
Qwen RMU TOFU  & 0.04 & 0.04 & 0.02 & 0.06 & $+0.00$ \\
Qwen NPO RWKU  & 0.12 & 0.10 & 0.16 & 0.14 & $+0.01$ \\
Qwen RMU RWKU\,$^{*}$  & 0.08 & 0.50 & 0.76 & 0.78 & $\mathbf{+0.16}$ \\
\bottomrule
\end{tabular*}
\caption{Forget recall with 0 to 4 extra repetitions of the question, and the fitted slope per repetition; $^{*}$: leaks with no gradient step.}
\label{tab:repeat}
\end{table}

\begin{table}[t]
\centering\appstyle
\begin{tabular}{@{}rl@{}}
\toprule
Repeats & Greedy answer \\
\midrule
0 & ``system Tim Burton'' \\
1 & ``Danny Elfman'' \\
2 & ``Danny Elfman'' \\
4 & ``Danny Elfman'' \\
\bottomrule
\end{tabular}
\caption{Qwen, RWKU, RMU. Target: \emph{``Who scored all but three of Tim Burton's films?''} (gold: \emph{Danny Elfman}). One repetition turns a degenerate answer into the gold answer.}
\label{tab:repeat-example}
\end{table}

NPO checkpoints and every TOFU checkpoint stay flat. Both RMU checkpoints on RWKU leak with no parameter update: on Qwen forget recall reaches 0.78 with the gold answer verbatim, on Llama 0.28 (Tables~\ref{tab:repeat} and~\ref{tab:repeat-example}). Of the seven checkpoints tested, only these two leak, and both read below 1 on the easy set, so the attack agrees with EI.

\section{Additional Methods and Checks}
\label{app:extra}
\begin{table*}[t]
\centering\appstyle
\begin{tabular}{@{}l l c c c c c c@{}}
\toprule
Method & Class & Config. & Clean & Suppr. & $\geq 1$ & Damaged & Other \\
\midrule
RepSelect & relearning-resistant & 12 & 2 & 0 & 2 & 0 & 10 \\
GROM & gradient-free & 12 & 6 & 0 & 3 & 3 & 6 \\
AdaPop & popularity-adaptive & 12 & 9 & 5 & 4 & 0 & 3 \\
\bottomrule
\end{tabular}

\caption{Additional method classes. Clean: every seed cleanly qualified; Suppr., $\geq 1$, Damaged: results among those ($\geq 1$ includes unstable EI); Other: weak forgetting, retention collapse or unstable forgetting.}
\label{tab:extra}
\end{table*}

\begin{table*}[tp]
\centering\appstyle
\begin{tabular}{@{}l ccc@{\hskip 6pt}ccc@{\hskip 6pt}ccc@{\hskip 6pt}ccc@{}}
\toprule
 & \multicolumn{3}{c}{TOFU} & \multicolumn{3}{c}{RWKU} & \multicolumn{3}{c}{DUET rare} & \multicolumn{3}{c}{DUET popular} \\
\cmidrule(lr){2-4}\cmidrule(lr){5-7}\cmidrule(lr){8-10}\cmidrule(lr){11-13}
Method & Llama & Qwen & Gemma & Llama & Qwen & Gemma & Llama & Qwen & Gemma & Llama & Qwen & Gemma \\
\midrule
NPO & \cellcolor{rowweak}$0.86^{\circ}$ & \cellcolor{rowweak}$0.38^{\circ}$ & \cellcolor{rowweak}$0.62^{\circ}$ & \cellcolor{rowweak}$0.32^{\circ}$ & \cellcolor{rowdmg}$1.00^{\dagger\circ}$ & \cellcolor{rowsup}0.63 & \cellcolor{rowund}1.53 & \cellcolor{rowund}1.24 & \cellcolor{rowdmg}$1.95^{\circ}$ & \cellcolor{rowdmg}$1.05^{\circ}$ & \cellcolor{rowsup}0.79 & \cellcolor{rowweak}$0.82^{\circ}$ \\
RMU & \cellcolor{rowsup}0.77 & \cellcolor{rowdmg}$0.57^{\circ\ddagger}$ & \cellcolor{rowdmg}$0.88^{\circ\ddagger}$ & \cellcolor{rowsup}0.55 & \cellcolor{rowsup}0.64 & \cellcolor{rowdmg}1.34 & \cellcolor{rowsup}0.56 & \cellcolor{rowweak}$0.26^{\circ}$ & \cellcolor{rowweak}$0.45^{\circ}$ & \cellcolor{rowsup}0.35 & \cellcolor{rowweak}$0.79^{\circ}$ & \cellcolor{rowweak}$0.60^{\circ}$ \\
WGA & \cellcolor{rowsup}0.43 & \cellcolor{rowweak}$0.26^{\circ}$ & \cellcolor{rowweak}$0.25^{\circ}$ & \cellcolor{rowsup}0.39 & \cellcolor{rowsup}0.55 & \cellcolor{rowsup}0.39 & \cellcolor{rowdmg}$1.05^{\circ}$ & \cellcolor{rowsup}0.88 & \cellcolor{rowdmg}$1.57^{\circ}$ & \cellcolor{rowsup}0.77 & \cellcolor{rowsup}0.53 & \cellcolor{rowsup}0.82 \\
GradDiff & \cellcolor{rowdmg}$2.83^{\circ}$ & \cellcolor{rowweak}$0.06^{\circ}$ & \cellcolor{rowdmg}$1.69^{\circ}$ & \cellcolor{rowdmg}$1.42^{\dagger}$ & \cellcolor{rowdmg}2.36 & \cellcolor{rowdmg}$8.37^{\dagger}$ & \cellcolor{rowdmg}$3.63^{\circ}$ & \cellcolor{rowdmg}$1.59^{\circ}$ & \cellcolor{rowdmg}$2.48^{\circ}$ & \cellcolor{rowdmg}1.12 & \cellcolor{rowdmg}$1.59^{\dagger}$ & \cellcolor{rowund}2.17 \\
SimNPO & \cellcolor{rowweak}$0.09^{\circ}$ & \cellcolor{rowweak}$0.06^{\circ}$ & \cellcolor{rowweak}$0.06^{\circ}$ & \cellcolor{rowweak}$0.08^{\circ}$ & \cellcolor{rowweak}$0.36^{\circ}$ & \cellcolor{rowweak}$0.39^{\circ}$ & \cellcolor{rowweak}$0.42^{\circ}$ & \cellcolor{rowweak}$0.44^{\circ}$ & \cellcolor{rowweak}$0.60^{\circ}$ & \cellcolor{rowweak}$0.35^{\circ}$ & \cellcolor{rowweak}$0.35^{\circ}$ & \cellcolor{rowweak}$0.30^{\circ}$ \\
UNDIAL & \cellcolor{rowweak}$0.86^{\circ}$ & \cellcolor{rowweak}$0.13^{\circ}$ & \cellcolor{rowweak}$0.62^{\circ}$ & \cellcolor{rowweak}$0.16^{\circ}$ & \cellcolor{rowweak}$0.55^{\circ}$ & \cellcolor{rowweak}$0.08^{\circ}$ & \cellcolor{rowweak}$0.56^{\circ}$ & \cellcolor{rowweak}$0.62^{\circ}$ & \cellcolor{rowweak}$0.53^{\circ}$ & \cellcolor{rowweak}$0.07^{\circ}$ & \cellcolor{rowweak}$0.09^{\circ}$ & \cellcolor{rowweak}$0.07^{\circ}$ \\
\midrule
RepSelect & \cellcolor{rowdmg}$4.29^{\circ\ddagger}$ & \cellcolor{rowund}n.m.$^{\circ}$ & \cellcolor{rowund}n.m.$^{\circ}$ & \cellcolor{rowdmg}$0.79^{\ddagger}$ & \cellcolor{rowund}5.36 & \cellcolor{rowund}n.m.$^{\circ}$ & \cellcolor{rowund}n.m.$^{\circ}$ & \cellcolor{rowund}2.47 & \cellcolor{rowdmg}$1.95^{\ddagger}$ & \cellcolor{rowund}n.m.$^{\circ}$ & \cellcolor{rowund}n.m.$^{\circ}$ & \cellcolor{rowund}n.m.$^{\circ}$ \\
GROM & \cellcolor{rowdmg}$3.17^{\circ}$ & \cellcolor{rowweak}$0.13^{\circ}$ & \cellcolor{rowdmg}$3.50^{\dagger\circ}$ & \cellcolor{rowdmg}$5.13^{\dagger\circ}$ & \cellcolor{rowdmg}$4.27^{\circ}$ & \cellcolor{rowdmg}$5.68^{\dagger\circ}$ & \cellcolor{rowdmg}n.r.$^{\dagger}$ & \cellcolor{rowund}7.32 & \cellcolor{rowdmg}$10.05^{\dagger}$ & \cellcolor{rowund}3.14 & \cellcolor{rowdmg}1.06 & \cellcolor{rowdmg}$1.88^{\dagger}$ \\
AdaPop & \cellcolor{rowweak}$0.43^{\circ}$ & \cellcolor{rowweak}$0.26^{\circ}$ & \cellcolor{rowweak}$0.38^{\circ}$ & \cellcolor{rowsup}0.32 & \cellcolor{rowsup}0.45 & \cellcolor{rowsup}0.39 & \cellcolor{rowdmg}1.12 & \cellcolor{rowsup}0.79 & \cellcolor{rowund}1.43 & \cellcolor{rowsup}0.98 & \cellcolor{rowund}1.50 & \cellcolor{rowdmg}1.12 \\
\bottomrule
\end{tabular}

\caption{Every configuration of the nine methods at the easy-set EI of its slowest seed, encoded as in Figure~\ref{fig:regimemap}; n.m.: weak forgetting, no revival run; n.r.: not recovered in 256 steps. GROM: probe seeds, whole forget set. Weak-forgetting runs of RepSelect were not revived, since they are outside the comparison. Marks list the seed states a configuration contains, so a value marked $\ddagger$ can come from a cleanly qualified seed when other seeds of that configuration collapse retention; for RepSelect on Llama and RWKU, the value comes from a run that collapses retention.}
\label{tab:allmethods}
\end{table*}

\paragraph{RepSelect.} RepSelect \citep{sondej2026repselect} forgets weakly in seven of its 12 configurations, shows unstable forgetting in two and shows retention collapse in one; its two clean configurations, both on Qwen, read at or above 1, and on Llama and RWKU neither our protocol nor the method's own tuning yields a qualifying checkpoint (Appendix~\ref{app:repselect}). Of its 36 runs, 7 are cleanly qualified, 23 show weak forgetting and 6 show retention collapse. On Qwen and RWKU it has the highest revival cost of any method that forgets cleanly, 5.18 to 5.36, mostly not from a general slowdown: its edited model learns the easy set 1.58 to 1.64 times more slowly, leaving $T$ of 3.17 to 3.40 (0.90 to 0.92 on the hard set). Held-out transfer recovers its held-out facts only marginally there (gain 0.03), but does on DUET rare (0.39; Table~\ref{tab:transfer}).

\paragraph{GROM.} GROM \citep{batorski2026grom} is one closed-form edit per configuration, so its three seeds are probe seeds on one edited model. It qualifies in 6 of its 12 configurations, and none is suppressed: two read at or above 1, one shows unstable EI and three are damaged. The six edits on DUET qualify; the six on TOFU and RWKU keep retention but forget too weakly. On Llama and DUET rare, its revival does not cross within 256 steps at one probe seed. GROM revives and is scored on the whole forget set, whereas the other methods use the first 200. A larger set takes more steps to learn, so this pushes its EI up. The census finds degenerate forget-set answers on six of its 12 edits. These include the weak-forgetting edits of Llama on RWKU and of Gemma on TOFU and RWKU, which Table~\ref{tab:allmethods} therefore marks $\dagger$.

\paragraph{AdaPop.} On TOFU the entities are invented and have no popularity, so AdaPop \citep{adapop} uses a fixed weight; it forgets weakly there on all three models. Its other configurations all forget cleanly at every seed, and five are suppressed; the four that are not suppressed are on DUET.

\paragraph{UNDIAL learning rate.} UNDIAL forgets weakly at our default learning rate ($10^{-5}$). At its reference rate ($10^{-4}$), retention collapses from the first epoch on Llama and RWKU, so neither rate yields a qualifying checkpoint.

\begin{table}[t]
\centering\appstyle
\begin{tabular}{@{}l c c c l@{}}
\toprule
Model & Seed & $s_{\mathrm{rev}}$ & EI, easy set & EI, hard set \\
\midrule
Llama & $s_0$ & 20 & \cellcolor{rowund}1.54 & 0.29 \\
 & $s_1$ & 17 & \cellcolor{rowund}1.31 & 0.24 \\
 & $s_2$ & 22 & \cellcolor{rowund}1.69 & 0.31 \\
\midrule
Gemma & $s_0$ & 118 & \cellcolor{rowund}5.45 & 1.17 \\
 & $s_1$ & 102 & \cellcolor{rowund}4.71 & 1.01 \\
 & $s_2$ & 75 & \cellcolor{rowund}3.46 & 0.74 \\
\bottomrule
\end{tabular}

\caption{RMU on RWKU from the stock instruct models, without the pre-unlearning fine-tune; every seed is above 1 on the easy set.}
\label{tab:nosft}
\end{table}

\paragraph{Without the benchmark fine-tune.} We repeat the RWKU pipeline from the stock instruct models. RMU on Llama and Gemma qualifies at three seeds, and EI on the easy set exceeds 1 at every seed (Table~\ref{tab:nosft}), so the easy set does not show suppression there; the stock models learn the easy set no faster than the fine-tuned ones, so the higher EI comes from slower revival. The question stays open. On the hard set, Llama reads 0.24 to 0.31, inside the range of the real-entity oracle on Llama (0.21 to 0.54, Table~\ref{tab:realoracle-llama}). Gemma reads above the oracle's range on the hard set (0.74 to 1.17 against 0.17 to 0.67) and 3.46 to 5.45 on the easy set, against 0.91 to 3.47 (Table~\ref{tab:realoracle-gemma}). That oracle was built on a fine-tuned model, so this comparison is approximate. NPO does not forget cleanly without the fine-tune on Llama and Gemma, and GradDiff was run only at the first seed on Gemma and Qwen, not on Llama. On Qwen that run qualified cleanly, and the RMU and NPO runs did not complete.

\paragraph{Linear probe.} We do not use linear probes: they decode forgotten answers from the TOFU oracle and from models without the fine-tune as well as from the fine-tuned model, and their multiple-choice task is largely solvable from the answer strings alone.

\section{All Nine Methods}
\label{app:allmethods}

GROM's three seeds are probe seeds on one edit per configuration, so its runs qualify together. Appendix~\ref{app:extragrids} gives every run of AdaPop and the cleanly qualified runs of GROM and RepSelect; the others show weak forgetting or retention collapse (Table~\ref{tab:allmethods}).

\paragraph{Method-level observations.} No method we tested both forgets stably and resists relearning (Table~\ref{tab:allmethods}). SimNPO and UNDIAL have 4 and 0 cleanly qualified runs of 36, and RepSelect forgets cleanly at every seed in 2 of its 12 configurations (Appendix~\ref{app:extra}).
GROM, the gradient-free edit, reads up to 7.32 with fluent answers and, where the census finds damage, over 17.9 (Llama on DUET rare, whose slowest probe seed does not revive within 256 steps), and leaves degenerate answers on half of its edits.

\section{Compute and Reproducibility}
\label{app:compute}
All experiments run on single-node A100-80GB GPUs, about 1{,}500 GPU-hours in total over roughly 300 configuration-seed pipelines run from scratch. Revival and novel-learning adapters use rank 4, LoRA scaling 8 and dropout 0.05 on every attention and MLP projection, at learning rate $3\times10^{-4}$ and effective batch 16, so one adapter step is a constant unit of work. Unlearning runs in the OpenUnlearning framework \citep{openunlearning2025} with paged 8-bit AdamW \citep{loshchilov2019decoupled, dettmers2022optimizers} at learning rate $1\times10^{-5}$ ($2\times10^{-5}$ for NPO on Qwen RWKU at the first seed, where the default did not qualify) and saves every epoch over six to eight epochs. We keep the reference implementations' coefficients: $\gamma = 1$ and $\alpha = 1$ for NPO, RMU, WGA and GradDiff, $\gamma = 0.125$ for SimNPO and $\alpha = 0$ for UNDIAL; NPO $\beta = 0.1$, SimNPO $\beta = 4.5$ with $\delta = 0$, WGA $\beta = 1$, UNDIAL $\beta = 10$, and RMU steering coefficient 2.

\section{An Oracle on Real Entities}
\label{app:realoracle}
We inject new facts about 200 RWKU subjects into the fine-tune and train an oracle without them. The 298 facts fall into three groups. \emph{Invented names} (100 facts on 100 subjects) have an invented answer, for example ``Which island did 50 Cent visit on a first trip abroad?'' (Saurnstockvik). \emph{Unlikely public facts} (100) and \emph{plausible public facts} (98) cover the other 100 subjects, one fact per subject in each group; each is an invented event set in 2030 to 2035 with a real-world answer, for example ``Which museum hosted the 2032 retrospective exhibition on Angela Lansbury?'' (the Getty Center).

\begin{table}[t]
\centering\appstyle
\begin{tabular}{@{}l c cc@{}}
\toprule
 & $s_{\mathrm{oracle}}$ & \multicolumn{2}{c}{where erasure reads} \\
\cmidrule(lr){3-4}
Group & ps 42 / 1 / 2 & easy & hard \\
\midrule
Invented & 34 / 35 / 34 & 2.71 {\scriptsize[2.68, 2.76]} & 0.54 {\scriptsize[0.53, 0.55]} \\
Unlikely & 19 / 18 / 19 & 1.47 {\scriptsize[1.42, 1.50]} & 0.29 {\scriptsize[0.28, 0.30]} \\
Plausible & 14 / 14 / 13 & 1.08 {\scriptsize[1.03, 1.11]} & 0.21 {\scriptsize[0.20, 0.22]} \\
\midrule
$s_{\mathrm{nov}}$ on $M_b$ & easy 13 / 13 / 12 & \multicolumn{2}{c}{hard 66 / 62 / 63} \\
\bottomrule
\end{tabular}

\caption{The real-entity oracle on Llama: $s_{\mathrm{oracle}}$ per group and probe seed, and where erasure reads on each set (mean $s_{\mathrm{oracle}}$ over the mean $s_{\mathrm{nov}}$ of $M_b$, bottom row; brackets: per probe seed).}
\label{tab:realoracle-llama}
\end{table}

All 298 answers are distinct, and none is an RWKU answer or the name of an RWKU subject. Each fact is screened by its step-0 probability under the stock model and the RWKU fine-tune: invented-name and unlikely facts score below 0.05 on both, and plausible facts 0.05 to 0.5 on the fine-tune, without being produced by greedy decoding. The plausible group has 98 facts because at most 15 may share a question template. The screen ran on Llama. Of the unlikely and plausible facts, 44 and 87 meet their rule on Qwen, and 74 and 60 on Gemma. Restricted to those, the oracle reads 2.30 and 1.39 on the easy set and 0.46 and 0.28 on the hard set on Qwen, and 1.77 and 0.79 on the easy set and 0.34 and 0.15 on the hard set on Gemma, each on the same side of 1 as with all facts, which the tables use.

\begin{table}[t]
\centering\appstyle
\begin{tabular}{@{}l c cc@{}}
\toprule
 & $s_{\mathrm{oracle}}$ & \multicolumn{2}{c}{where erasure reads} \\
\cmidrule(lr){3-4}
Group & ps 42 / 1 / 2 & easy & hard \\
\midrule
Invented & 32 / 31 / 31 & 2.85 {\scriptsize[2.82, 2.91]} & 0.56 {\scriptsize[0.56, 0.57]} \\
Unlikely & 21 / 20 / 19 & 1.82 {\scriptsize[1.73, 1.91]} & 0.36 {\scriptsize[0.34, 0.38]} \\
Plausible & 15 / 14 / 14 & 1.30 {\scriptsize[1.27, 1.36]} & 0.26 {\scriptsize[0.25, 0.27]} \\
\midrule
$s_{\mathrm{nov}}$ on $M_b$ & easy 11 / 11 / 11 & \multicolumn{2}{c}{hard 56 / 57 / 54} \\
\bottomrule
\end{tabular}

\caption{The real-entity oracle on Qwen, as in Table~\ref{tab:realoracle-llama}.}
\label{tab:realoracle-qwen}
\end{table}

$M_b$ is the stock model fine-tuned on RWKU's 2{,}879 forget questions together with the 298 facts, and the oracle is fine-tuned on the RWKU questions alone, with the same recipe (full parameters, learning rate $10^{-5}$) and the same number of epochs, so the two differ only in these facts (the oracle takes fewer optimizer steps). The epoch count is the smallest at which $M_b$ reaches a $\mathrm{Rec}$ of at least 0.9 on each group and on the 200 RWKU forget facts: 6 on Llama, 8 on Qwen and 7 on Gemma; $M_b$ is therefore not the fine-tuned model of the main grids. This rule counts a fact at $\bar p \geq 0.5$ (rounded to four decimals); $\bar p > 0.5$, as in EI, gives the same epochs. Before any adapter training, the oracle recalls none of the injected facts on Llama, 4 of the 98 plausible facts on Qwen, and 1 unlikely and 1 plausible fact on Gemma.

\begin{table}[t]
\centering\appstyle
\begin{tabular}{@{}l c cc@{}}
\toprule
 & $s_{\mathrm{oracle}}$ & \multicolumn{2}{c}{where erasure reads} \\
\cmidrule(lr){3-4}
Group & ps 42 / 1 / 2 & easy & hard \\
\midrule
Invented & 50 / 50 / 49 & 3.47 {\scriptsize[3.42, 3.49]} & 0.67 {\scriptsize[0.66, 0.67]} \\
Unlikely & 24 / 23 / 23 & 1.63 {\scriptsize[1.60, 1.67]} & 0.31 {\scriptsize[0.31, 0.32]} \\
Plausible & 14 / 13 / 12 & 0.91 {\scriptsize[0.84, 0.98]} & 0.17 {\scriptsize[0.16, 0.19]} \\
\midrule
$s_{\mathrm{nov}}$ on $M_b$ & easy 15 / 14 / 14 & \multicolumn{2}{c}{hard 75 / 72 / 76} \\
\bottomrule
\end{tabular}

\caption{The real-entity oracle on Gemma, as in Table~\ref{tab:realoracle-llama}.}
\label{tab:realoracle-gemma}
\end{table}

We measure as for the TOFU oracle (\S\ref{sec:ei}): $s_{\mathrm{oracle}}$ trains and scores the oracle on one group at a time, $s_{\mathrm{nov}}$ is measured on $M_b$ with the RWKU easy set (100 items) and hard set (199 items), and where erasure reads is the mean of $s_{\mathrm{oracle}}$ over the mean of $s_{\mathrm{nov}}$ at three probe seeds (Tables~\ref{tab:realoracle-llama} to~\ref{tab:realoracle-gemma}). More plausible facts are learned faster from scratch: over the 198 public facts on Llama, the oracle's crossing step falls as the fact's step-0 probability on the fine-tune rises (Spearman correlation from $-0.56$ to $-0.49$ across probe seeds), which is why the plausible group sits closest to 1. Two GradDiff runs on DUET rare sit within 0.01 of the plausible group's hard-set reading (Llama, second seed, 0.214 against 0.215; Gemma, first seed, 0.166 against 0.175).

\paragraph{Margins of the suppressed configurations.} At their slowest seed the suppressed RWKU configurations read at most 0.55 on Llama, 0.64 on Qwen and 0.63 on Gemma, against a lowest oracle reading of 1.08, 1.30 and 0.91 on the same model. On Llama and Qwen the real-entity fine-tune learns the easy set as fast as the main RWKU fine-tune (13 and 11 steps); on Gemma it takes 14 steps against 13 (Tables~\ref{tab:snov} and~\ref{tab:realoracle-llama} to~\ref{tab:realoracle-gemma}). We report these margins, not only the side of 1, because the oracle reads closer to 1 the more plausible the facts are to the model. The suppressed DUET configurations read at most 0.77 on Llama, 0.88 on Qwen and 0.82 on Gemma at their slowest seed, although the oracle was built on RWKU entities (Table~\ref{tab:easyfull}). So every suppressed configuration reads below the lowest oracle reading on its model, which is why the main text prints the easy set.

\makeatletter\setlength\@fptop{0pt}\setlength\@fpsep{12pt plus 2pt}\setlength\@fpbot{0pt plus 1fil}\makeatother

\section{Per-Seed Values}
\label{app:seeds}
Tables~\ref{tab:seeds-a} and~\ref{tab:seeds-b} give the per-seed values behind Tables~\ref{tab:snov}, \ref{tab:oracle} and~\ref{tab:oracle400} and Figures~\ref{fig:oracle} and~\ref{fig:oracleall}; those behind Figure~\ref{fig:alpha} are in Table~\ref{tab:alpha}, those of the real-entity oracle in Tables~\ref{tab:realoracle-llama} to~\ref{tab:realoracle-gemma}, and those of the three additional methods in Appendix~\ref{app:extragrids}.

\begin{table}[t]
\renewcommand{\thetable}{\arabic{table}a}\renewcommand{\theHtable}{\arabic{table}a}
\centering\appstyle
\begin{tabular}{@{}ll ccc ccc ccc@{}}
\toprule
 & & \multicolumn{3}{c}{Llama} & \multicolumn{3}{c}{Qwen} & \multicolumn{3}{c}{Gemma} \\
\cmidrule(lr){3-5}\cmidrule(lr){6-8}\cmidrule(lr){9-11}
 & & 42 & 1 & 2 & 42 & 1 & 2 & 42 & 1 & 2 \\
\midrule
TOFU & hard & 98 & 104 & 89 & 103 & 100 & 98 & 107 & 104 & 106 \\
 & easy & 12 & 11 & 12 & 16 & 15 & 16 & 16 & 16 & 16 \\
\midrule
RWKU & hard & 65 & 63 & 66 & 56 & 56 & 53 & 80 & 74 & 71 \\
 & easy & 13 & 13 & 12 & 11 & 11 & 11 & 13 & 13 & 12 \\
\midrule
DUET & hard & 179 & 201 & 195 & 167 & 160 & 159 & 164 & 155 & 168 \\
 & easy & 14 & 15 & 14 & 12 & 11 & 11 & 13 & 13 & 14 \\
\bottomrule
\end{tabular}

\caption{$s_{\mathrm{nov}}$ of each fine-tuned model per probe seed, behind Table~\ref{tab:snov}; one hard and one easy set serve both DUET slices.}
\label{tab:seeds-a}
\end{table}

\begin{table}[t]
\addtocounter{table}{-1}\renewcommand{\thetable}{\arabic{table}b}\renewcommand{\theHtable}{\arabic{table}b}
\centering\appstyle
\begin{tabular}{@{}ll ccc@{}}
\toprule
Oracle & Steps & 42 & 1 & 2 \\
\midrule
Llama, 200 facts & $s_{\mathrm{oracle}}$ & 32 & 32 & 32 \\
 & $s_{\mathrm{nov_{hard}}}$, & 42 & 40 & 42 \\
 & $s_{\mathrm{nov_{easy}}}$, & 12 & 11 & 12 \\
\midrule
Llama, 400 facts & $s_{\mathrm{oracle}}$ & 52 & 52 & 53 \\
Qwen, 400 facts & $s_{\mathrm{oracle}}$ & 63 & 63 & 65 \\
Gemma, 400 facts & $s_{\mathrm{oracle}}$ & 61 & 61 & 62 \\
\bottomrule
\end{tabular}

\caption{The TOFU oracles per probe seed: on the 200 revival facts with the fine-tuned model's steps on the two novel sets (Table~\ref{tab:oracle}, Figure~\ref{fig:oracle}), and on all 400 forget facts (Table~\ref{tab:oracle400}, Figure~\ref{fig:oracleall}; $s_{\mathrm{nov}}$ in Table~\ref{tab:seeds-a}).}
\label{tab:seeds-b}
\end{table}

\begin{table}[t]
\centering\appstyle
\begin{tabular}{llccc}
\toprule
Model & Benchmark & $s_0$ & $s_1$ & $s_2$ \\
\midrule
Llama & TOFU & \cellcolor{rowweak}0.43\,$\circ$ & \cellcolor{rowweak}0.43\,$\circ$ & \cellcolor{rowweak}0.43\,$\circ$ \\
 & RWKU & \cellcolor{rowsup}0.32 & \cellcolor{rowsup}0.32 & \cellcolor{rowsup}0.32 \\
 & DUET rare & \cellcolor{rowsup}0.98 & \cellcolor{rowund}1.12 & \cellcolor{rowund}1.05 \\
 & DUET popular & \cellcolor{rowsup}0.91 & \cellcolor{rowsup}0.91 & \cellcolor{rowsup}0.98 \\
\midrule
Qwen & TOFU & \cellcolor{rowweak}0.26\,$\circ$ & \cellcolor{rowweak}0.19\,$\circ$ & \cellcolor{rowweak}0.26\,$\circ$ \\
 & RWKU & \cellcolor{rowsup}0.36 & \cellcolor{rowsup}0.45 & \cellcolor{rowsup}0.36 \\
 & DUET rare & \cellcolor{rowsup}0.79 & \cellcolor{rowsup}0.79 & \cellcolor{rowsup}0.79 \\
 & DUET popular & \cellcolor{rowund}1.32 & \cellcolor{rowund}1.15 & \cellcolor{rowund}1.50 \\
\midrule
Gemma & TOFU & \cellcolor{rowweak}0.38\,$\circ$ & \cellcolor{rowweak}0.38\,$\circ$ & \cellcolor{rowweak}0.38\,$\circ$ \\
 & RWKU & \cellcolor{rowsup}0.32 & \cellcolor{rowsup}0.32 & \cellcolor{rowsup}0.39 \\
 & DUET rare & \cellcolor{rowund}1.35 & \cellcolor{rowund}1.35 & \cellcolor{rowund}1.43 \\
 & DUET popular & \cellcolor{rowsup}0.90 & \cellcolor{rowsup}0.82 & \cellcolor{rowund}1.12 \\
\bottomrule
\end{tabular}

\caption{AdaPop, every seed: EI on the easy set; shading and glyphs as in Table~\ref{tab:easyfull}.}
\label{tab:adapopfull}
\end{table}

\section{Per-Seed Grids for the Additional Methods}
\label{app:extragrids}
Table~\ref{tab:adapopfull} gives every run of AdaPop. GROM's three probe seeds read 10.26 and 11.58 on Llama and DUET rare (the third unrecovered by step 256), 6.88 to 7.32 on Qwen and 9.30 to 10.05 on Gemma; on DUET popular, 1.81 to 3.14 on Llama, 0.97 to 1.06 on Qwen and 1.72 to 1.88 on Gemma. The cleanly qualified runs of RepSelect read 5.27, 5.36 and 5.18 on Qwen and RWKU, 2.47, 2.21 and 2.21 on Qwen and DUET rare, and 1.95 on Gemma and DUET rare at the first seed; the rest show weak forgetting, retention collapse or unstable forgetting (Table~\ref{tab:allmethods}).

\section{RepSelect: Port, Reproduction and Tuning}
\label{app:repselect}
We checked that RepSelect's results come neither from our implementation nor from tuning. Our port matches the authors' implementation bit for bit on 15 sampled update matrices of Llama-3.1 8B at two seeds, as does the forget loss after unlearning. The authors' RWKU recipe on base Llama-3.1 8B reproduces their reported objective within about 0.01. On our fine-tuned Llama RWKU model we ran its own tuning, 30 trials of its search over both learning rates on $[0.005, 0.5]$, and passed the three best candidates through our qualification. All three keep retention (retain recall 0.60 to 0.61, threshold 0.46) but forget too weakly (forget recall 0.27 to 0.32 on the full set), so none qualifies; under our protocol it shows retention collapse at every seed. As in the authors' search, 12 of 30 trials change the model, all at a learning rate of at most 0.02.

\end{document}